\documentclass[11pt]{article}
\usepackage{learning_safety}
\usepackage{float}
\usepackage[bottom]{footmisc}
\usepackage{etoc}

\newcommand{\papertitle}{SafeRobo: Real-World Data for Training Generalist Robots in Safe Manipulation}
\hypersetup{
  pdftitle={\papertitle},
  pdfauthor={Pengteng Li, Ruxue Wen, Xijie Wang, Xiqin Zhou, Dong Fan, Bowen Sun, Mingyang Yang, Hui Xiong},
  pdfsubject={Draft technical-report template for a robot manipulation safety dataset},
  pdfkeywords={robot manipulation, safety, demonstration dataset}
}

\newcommand{\projectweb}{\url{https://www.inclusion-ai.org/SafeRobo}}
\newcommand{\datasetlink}{\href{https://huggingface.co/datasets/inclusionAI/SafeRobo}{Hugging Face}}
\newcommand{\modelscopelink}{\href{https://www.modelscope.cn/datasets/inclusionAI/SafeRobo}{ModelScope}}
\newcommand{\githublink}{\url{https://github.com/inclusionAI/qsafe}}

\begin{document}
\etocdepthtag.toc{main}

\noindent\makebox[\linewidth][s]{%
    \raisebox{-0.5\height}{\includegraphics[height=32pt]{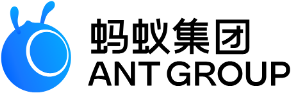}}%
    \hfill
    \raisebox{-0.5\height}{\includegraphics[height=28pt]{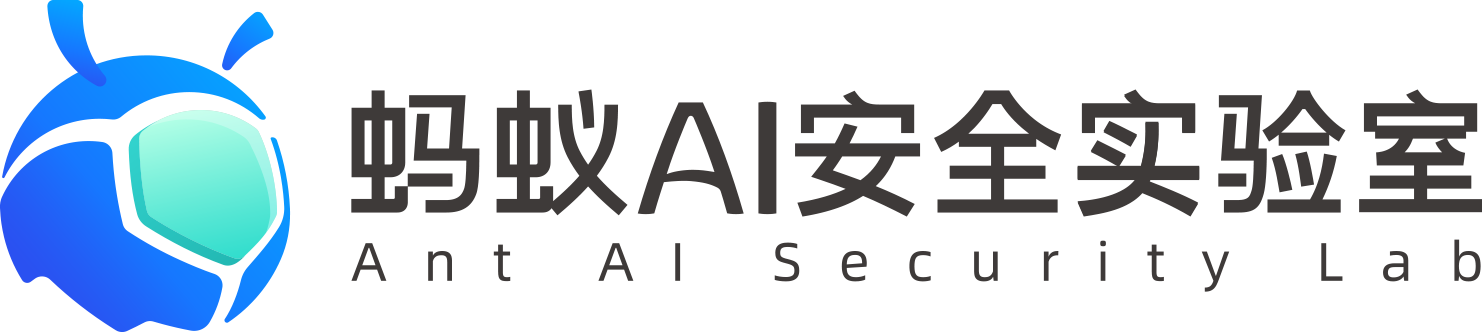}}%
    \hfill
    \raisebox{-0.5\height}{\includegraphics[height=42pt]{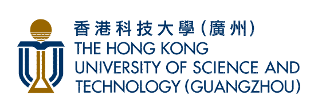}}%
  }\par
  \vspace{8pt}

\abreporttitle{SafeRobo: Real-World Data for Training\\
Generalist Robots in Safe Manipulation}

\vspace{-8pt}
\begingroup
\renewcommand{\thefootnote}{\fnsymbol{footnote}}
\begin{center}
  {\bfseries\fontsize{11}{16}\selectfont
    Pengteng Li\textsuperscript{1,2,3,}\footnote[2]{\label{fn:equal-contribution}Equal contribution.}\quad
    Ruxue Wen\textsuperscript{1,2,\hyperref[fn:equal-contribution]{\textdagger}}\quad
    Xijie Wang\textsuperscript{1,2,\hyperref[fn:equal-contribution]{\textdagger}}\quad
    Xiqin Zhou\textsuperscript{1,2,\hyperref[fn:equal-contribution]{\textdagger}}\par
    \vspace{4pt}
    Dong Fan\textsuperscript{1}\quad
    Bowen Sun\textsuperscript{1,2}\quad
    Mingyang Yang\textsuperscript{1,2,}\footnote[1]{\label{fn:corresponding}%
      Corresponding authors: Mingyang Yang
      (\href{mailto:xiaochi.ymy@antgroup.com}{xiaochi.ymy@antgroup.com});
      Hui Xiong (\href{mailto:xionghui@ust.hk}{xionghui@ust.hk}).}\quad
    Hui Xiong\textsuperscript{3,\hyperref[fn:corresponding]{*}}\par}
  \vspace{7pt}
  {\small
    \textsuperscript{1}Ant Group\qquad
    \textsuperscript{2}Ant AI Security Lab\qquad
    \textsuperscript{3}HKUST(GZ)\par}
\end{center}
\endgroup
\setcounter{footnote}{0}
\vspace{0pt}

\phantomsection
\addcontentsline{toc}{section}{Abstract}
\label{sec:abstract}
\begin{ababstract}
\abstractheading
Embodied foundation models are advancing rapidly, yet learning safe
physical behavior remains constrained by the scarcity of large-scale
real-world robot data that connect risk handling with task execution.
We introduce \textbf{SafeRobo}, the first real-world safety dataset
for robot manipulation.
To establish a consistent basis for SafeRobo, we develop a manipulation safety framework that specifies the physical risks to address and the expected robot responses.
SafeRobo comprises \textbf{500 hours} of real-world manipulation data,
organized into \textbf{38,148 complete trajectories} across
\textbf{four robot platforms}, covering bare-hand interference,
hand-held-object interference, and non-target obstacle avoidance.
These trajectories connect motion adjustment, stopping, and task resumption after clearance, preserving safety responses within complete, general manipulation.
We then study how embodied foundation models learn from this safety
experience through continued pretraining (CPT) followed by
task-specific post-training.
Real-robot experiments show improvements in safety responses and
autonomous recovery alongside broad gains in task performance.
We further examine how this safety experience generalizes to unfamiliar
interference, downstream tasks, and different robot embodiments.
SafeRobo CPT also supports safety adaptation with limited downstream
safety data.
Increasing training scale improves safety-constrained success and
generalization, while studies of data diversity show further gains
in scene generalization and cross-robot transfer.
These findings guide the use and expansion of real-world safety
data, providing a data foundation for training general-purpose
robots that combine safe behavior with broad manipulation competence.
\par\vspace{8pt}
\abmeta{Project Web:}{\projectweb}
\abmeta{Datasets:}{\datasetlink\quad\textbar\quad\modelscopelink}
\abmeta{Github:}{\githublink}
\end{ababstract}

\clearpage
\begingroup
\abcontentsstyle
\etocsettagdepth{main}{subsection}
\etocsettagdepth{appendix}{none}
\tableofcontents
\endgroup
\clearpage

\begin{figure}
  \centering
  \captionsetup{name=Figure,labelsep=colon}
  \includegraphics[width=\linewidth]{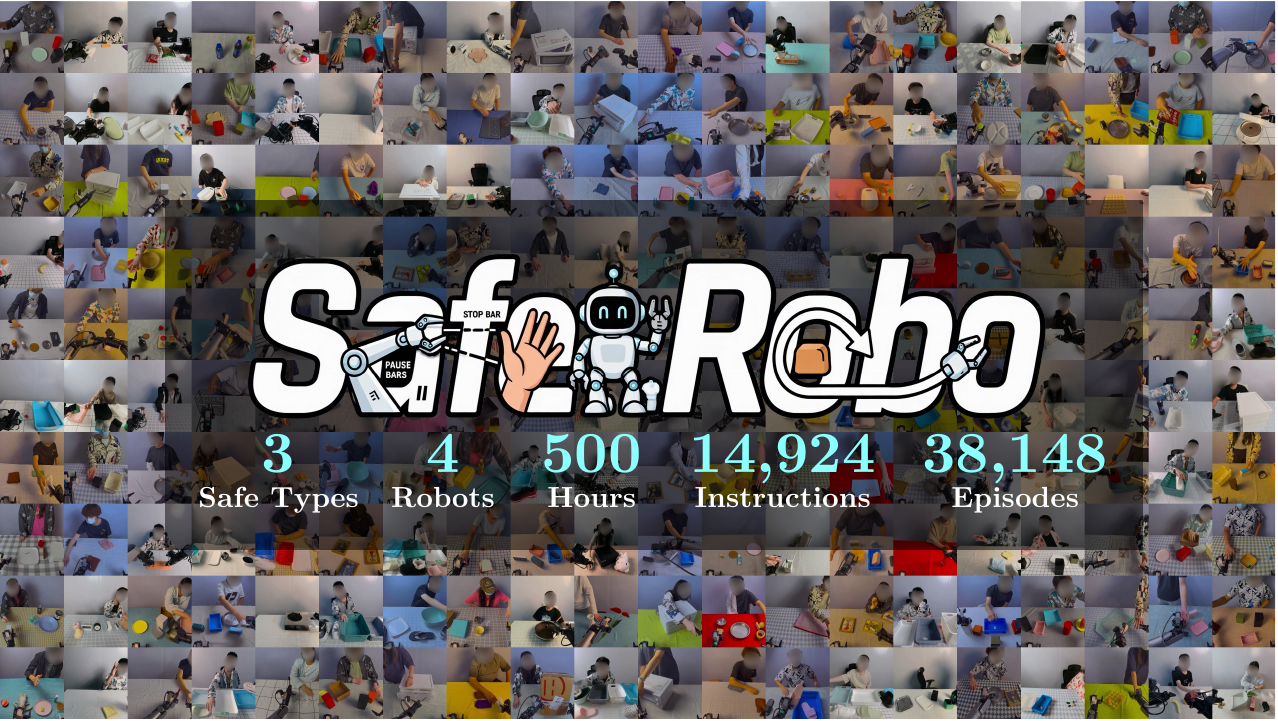}
  \caption{\textbf{Introducing SafeRobo.}
    SafeRobo is the first real-world safety dataset for robot manipulation.
    It comprises 500 hours of demonstrations spanning 14,924 unique
    instructions and 38,148 trajectories across four robot platforms---\mbox{AGIBOT G1},
    \mbox{AgileX Cobot Magic}, \mbox{Galaxea R1 Lite}, and \mbox{Galaxea R1 Pro}---and three safety
    scenarios: bare-hand interference, hand-held-object interference, and
    non-target obstacle avoidance.}
  \label{fig:saferobo-overview}
\end{figure}

\section{Introduction}\label{sec:introduction}

\begingroup
\setlength{\emergencystretch}{2em}

Large-scale, high-quality datasets~\citep{ego4d,agibot,umi} have driven rapid progress in generalist embodied models~\citep{cosmos3,pi05,groot}. This progress spans vision--language--action (VLA) models~\citep{openvla,pi0,pi05}, world--action models (WAMs)~\citep{uniwam,internw0,geact}, and agentic robotic systems~\citep{saycan,voxposer}. As embodied models generalize to increasingly diverse tasks and environments, learning safe physical behavior becomes critical for real-world deployment. During manipulation, a robot must carry out its task without injuring people or causing damage to nearby objects or to itself. Yet learning policies that respect these safety constraints remains underexplored~\citep{rethinking}. In particular, robots must learn when to adjust their motion, when to stop, and how to resume the task after risks have cleared.

Recent work has advanced embodied safety through dedicated
benchmarks~\citep{asimov,harp}, safety-aware policy
learning~\citep{safevla}, and safety-oriented
datasets~\citep{roboshackles,liberosafety}.
A central bottleneck remains the scarcity of large-scale real-world
robot data for learning safe behavior during task execution.
Synthetic data and simulation-based trajectories provide valuable
supervision~\citep{roboshackles,liberosafety}, while reliable safety
on physical robots remains a challenge~\citep{harp}.
Addressing this gap requires real-world robot data collected under
clear safety requirements, showing how robots handle risks within
complete manipulation tasks.
Such data should support learning safe behavior alongside task
competence, with real-robot evaluation establishing their benefits
for both safety and task performance.

\begin{table}
  \centering
  \caption{\textbf{Comparison of safety and human--robot interaction (HRI) datasets.}
    SafeRobo combines large-scale real-world robot data with explicit risk
    supervision, supporting safety learning across human interference and
    non-target obstacle avoidance.}
  \label{tab:safety-data-comparison}
  \begingroup
  \small
  \setlength{\tabcolsep}{4pt}
  \renewcommand{\arraystretch}{1.15}
  \begin{tabular}{
    >{\raggedright\arraybackslash}p{\dimexpr0.25\linewidth-2\tabcolsep\relax}
    >{\raggedright\arraybackslash}p{\dimexpr0.21\linewidth-2\tabcolsep\relax}
    >{\raggedright\arraybackslash}p{\dimexpr0.18\linewidth-2\tabcolsep\relax}
    >{\centering\arraybackslash}p{\dimexpr0.10\linewidth-2\tabcolsep\relax}
    >{\raggedleft\arraybackslash}p{\dimexpr0.12\linewidth-2\tabcolsep\relax}
    >{\raggedleft\arraybackslash}p{\dimexpr0.14\linewidth-2\tabcolsep\relax}}
    \toprule
\multicolumn{6}{@{}c@{}}{\abtableheader{%
\begin{tabular}{
    >{\raggedright\arraybackslash}p{\dimexpr0.25\linewidth-2\tabcolsep\relax}
    >{\raggedright\arraybackslash}p{\dimexpr0.21\linewidth-2\tabcolsep\relax}
    >{\raggedright\arraybackslash}p{\dimexpr0.18\linewidth-2\tabcolsep\relax}
    >{\centering\arraybackslash}p{\dimexpr0.10\linewidth-2\tabcolsep\relax}
    >{\raggedleft\arraybackslash}p{\dimexpr0.12\linewidth-2\tabcolsep\relax}
    >{\raggedleft\arraybackslash}p{\dimexpr0.14\linewidth-2\tabcolsep\relax}}
\textcolor{abBlue}{\textbf{Dataset}} &
    \textcolor{abBlue}{\textbf{Source}} &
    \textcolor{abBlue}{\textbf{Focus}} &
    \textcolor{abBlue}{\textbf{Tasks}} &
    \textcolor{abBlue}{\textbf{Hours}} &
    \textcolor{abBlue}{\textbf{Episodes}} \\
\end{tabular}}}\\
\midrule
    LIBERO-Safety~\citep{liberosafety} &
    Simulation & Safety & 75 & 47.83 & 19,664 \\
    HARP-Bench~\citep{harp} &
    Simulation & HRI & 37 & - & 11,100 \\
    HazardArena~\citep{hazardarena} &
    Sim. + real & Safety & 51 & - & 2,000\textsuperscript{*} \\
    HABIT~\citep{habit} &
    Real robot & HRI & 60 & 164.19 & 10,563 \\
    \midrule
    \rowcolor{abMist}
    \textbf{SafeRobo (ours)} &
    \textbf{Real robot} & \textbf{Safety} & 45 & 500.00 & 38,148 \\
    \bottomrule
  \end{tabular}
  \par\vspace{3pt}
  \begin{minipage}{\linewidth}
    \footnotesize\textsuperscript{*}Includes 1,000 safe demonstrations and 1,000 generated refusal trajectories for the 10-pair main experimental suite.
  \end{minipage}
\endgroup
\end{table}

To fill this gap, we introduce \textbf{SafeRobo}, the first real-world
safety dataset for robot manipulation.
Building this dataset requires consistent criteria for identifying physical
risks during a task and determining how the robot should respond.
We therefore define a manipulation safety framework that organizes
physical risks and specifies expected robot responses, guiding
data collection and annotation.
The resulting SafeRobo comprises \textbf{500 hours} of demonstrations spanning
\textbf{38,148 complete trajectories} across \textbf{four robot platforms} as shown in \cref{fig:saferobo-overview,tab:safety-data-comparison}.
The dataset covers bare-hand interference, hand-held-object interference,
and non-target obstacle avoidance.
Complete trajectories capture motion adjustment, stopping, and task
resumption after clearance, preserving the context needed to learn
when to intervene and how to continue toward the original goal.
Arm-specific risk annotations connect evolving risk states with
recorded actions, supporting joint learning of risk assessment
and action generation.
\Cref{tab:safety-data-comparison} highlights the scale of SafeRobo's
real-world data.
Complete trajectories and explicit risk supervision help robots learn
to protect people and nearby objects while progressing toward their
manipulation goals.

To understand how this experience can support safe, goal-directed
manipulation, we study continued pretraining (CPT) on
\textbf{SafeRobo} across VLA and WAM models, followed by
task-specific post-training.
Our real-robot evaluation pairs task outcomes with fine-grained
behavioral metrics for response correctness, timeliness, and
autonomous recovery, directly assessing how robots handle
interference and resume execution after clearance.
We further examine safety generalization under unfamiliar interference,
during downstream task adaptation, and across robot embodiments.
Complementary simulation benchmarks assess safety, robustness,
and generalization after benchmark-specific adaptation.
We compare safety--general data mixtures during post-training
to assess whether prior safety experience supports adaptation
with limited downstream safety data while maintaining general
task competence.
We further study training scale, instruction coverage, and
source-platform diversity to guide the expansion of safety data.
These studies yield five key findings on how robots learn from
real-world safety data and how to expand its coverage:

\begin{tcolorbox}[
    breakable,
    lines before break=3,
    colback=abMist,
    colframe=abMistEdge,
    boxrule=0.5pt,
    arc=2pt,
    left=8pt,
    right=8pt,
    top=6pt,
    bottom=6pt
]
\noindent\textcolor{abBlue}{\textbf{Key findings:}}
\begin{enumerate}[leftmargin=*,itemsep=0pt,parsep=0pt,topsep=4pt]
\interlinepenalty=10000

    \item \textcolor{abBlue}{\textbf{SafeRobo CPT improves safety alongside task competence.}}
    Training with SafeRobo improves the correctness and timeliness
    of risk responses and strengthens autonomous recovery,
    with broad gains in general-task performance.

    \item \textcolor{abBlue}{\textbf{SafeRobo supports safety generalization across interference conditions, tasks, and embodiments.}}
    Safety experience can complement ordinary task demonstrations,
    helping robots respond more safely even without safety demonstrations
    for the target task or robot.

    \item \textcolor{abBlue}{\textbf{SafeRobo CPT supports adaptation with limited downstream safety data.}}
    Risk responses improve even when most post-training data
    come from general manipulation tasks.

    \item \textcolor{abBlue}{\textbf{Scaling safety training supports more reliable manipulation.}}
    Across the evaluated scales, larger-scale SafeRobo training
    improves safety-constrained task completion, perturbation
    robustness, and scene generalization.

    \item \textcolor{abBlue}{\textbf{Broader SafeRobo coverage strengthens downstream transfer.}}
    Expanding instruction coverage alongside data volume improves
    scene generalization, while broader source-platform coverage
    strengthens cross-robot transfer with a similar amount of
    training data.
\end{enumerate}
\end{tcolorbox}

\noindent These findings establish SafeRobo as a real-world data
foundation for embodied safety, supporting systematic learning
and evaluation of safe behavior.
By connecting safety requirements with robot experience and model
training, SafeRobo provides a data-centric path toward making safety
an integral capability of general-purpose embodied models.
Our main contributions are:
\begin{itemize}[leftmargin=*,itemsep=3pt,topsep=4pt]
    \item \textbf{A large-scale real-world data foundation for safe manipulation.}
    We release \textbf{SafeRobo,} the first real-world safety dataset for robot
    manipulation, comprising \textbf{500 hours} and
    \textbf{38,148 complete trajectories} across four diverse robot platforms.
    Complete task trajectories and risk annotations provide
    complementary supervision for learning safe behavior within
    general manipulation.

    \item \textbf{A principled framework connecting safety requirements with robot behavior.}
    We distinguish potential harms from risk-inducing factors and define
    expected robot responses. This clarifies dataset coverage
    and guides data collection, annotation, and behavioral evaluation.

    \item \textbf{A systematic study guiding the use and expansion of safety data.}
    We establish the value of SafeRobo CPT for learning safe behavior
    alongside broad gains in task competence.
    Our studies of safety generalization, downstream data mixtures, training
    scale, and data diversity show how to integrate safety data into training
    and expand coverage to improve transfer.
\end{itemize}

\endgroup

\section{Related Work}\label{sec:related-work}

\begingroup
\renewcommand{\abinlinecitefont}{\footnotesize}
\setlength{\emergencystretch}{2em}

\subsection{Datasets for Robot Learning}\label{sec:related-datasets}
Robot learning draws on real-robot demonstrations, human recordings, and simulated trajectories~\citep{datapyramid}. Real-robot datasets expand task and platform coverage through distributed collection~\citep{robonet,roboagent,bridgev2,droid,oxe}, multimodal and bimanual recording~\citep{rh20t,robomind,robocoin}, and everyday manipulation~\citep{agibot,galaxea,bimanual1500}, with failures and corrections providing additional supervision~\citep{robomind,bimanual1500}. Teleoperation~\citep{roboturk}, handheld devices~\citep{umi,fastumi,fastumi100k}, and wearable interfaces~\citep{dexumi} make collection more accessible. Human videos~\citep{epickitchens,ego4d,egoexo4d} and manipulation annotations~\citep{egodex,egoverse} provide complementary experience for learning robot control~\citep{egomimic,egoscale}. Simulation supports reproducible evaluation~\citep{rlbench,calvin,libero} and large-scale demonstration generation~\citep{mimicgen,maniskill3,robocasa,robotwin2}, while image--text pairs~\citep{cc12m,laion} and videos~\citep{howto100m,something} broaden visual and temporal understanding. However, large-scale real-world data dedicated to learning safe robot
manipulation remain scarce.
SafeRobo expands this data foundation with 500 hours of safety-oriented
real-world manipulation data across four robot platforms.

\subsection{Generalist Robot Models}\label{sec:related-models}
Generalist robot models combine vision--language understanding~\citep{clip,llava}, robot perception~\citep{r3m,vc1}, and learning from demonstrations~\citep{act,diffusionpolicy} to support manipulation across tasks and robot platforms~\citep{rt1,oxe,octo}. VLA models map visual observations and instructions to actions~\citep{rt2,openvla,pi0,rdt}. Recent work improves learning from diverse data~\citep{pi05,lingbot,qwenvla,qwenrobot,xiaomi1} and deployment experience~\citep{pi06}, while preserving learned capabilities~\citep{walloss}, incorporating reasoning~\citep{geminirobotics,galaxea,g05,rynnbrain}, and reducing computational costs~\citep{smolvla,xiaomi0,hyembodied}. Alongside these policies, video prediction models learn how scenes evolve~\citep{gr1,dreamdojo}. WAMs combine future-state prediction with action generation, linking anticipated scene changes to robot behavior~\citep{uniwam,internw0,geact,groot,cosmos3}. Advances in task understanding and object localization~\citep{palme,saycan,voxposer,pivot} also support robot-use agents that execute multi-step tasks through code and tools~\citep{codeaspolicies,rua,harnesspai}. Execution feedback helps refine their programs and generate demonstrations for policy training~\citep{embodiedswe,harnesspai}. However, learning safe behavior as an integral capability of generalist
robot models remains underexplored~\citep{rethinking,harp,hazardarena,safevlabench}.
We evaluate SafeRobo through CPT and task-specific post-training across
VLA and WAM backbones, assessing how safety experience improves risk
responses and autonomous recovery alongside task performance.

\subsection{Safety in Robot Manipulation}\label{sec:related-safety}

Robot safety research studies how to identify risks, evaluate behavior, and prevent harm during training and deployment~\citep{vlasafety,rethinking}. Existing benchmarks evaluate hazardous instructions, unsafe plans, and adversarial inputs~\citep{asimov,egosafetybench,safeagentbench,agentsafe,robopair,badrobot}, while manipulation benchmarks assess physical safety throughout task execution alongside task completion~\citep{vlaarena,liberosafety,hazardarena,safevlabench}. Complementary methods improve safety through constrained policy learning~\citep{safevla,shieldvla}, plan verification~\citep{roboguard}, and runtime control checks~\citep{safenight}. Safety-oriented training data include synthetic hazard scenarios with action supervision~\citep{roboshackles}, simulated collision-free trajectories~\citep{liberosafety}, and safe-execution and refusal trajectories in simulation and on physical robots~\citep{hazardarena}. HRI research contributes safety evaluation around moving people through HARP-Bench~\citep{harp} and real-robot data for coordination and collision avoidance through HABIT~\citep{habit}. HRI datasets emphasize human--robot coordination, while SafeRobo
addresses human interference and non-target obstacle avoidance.
Its safety framework, complete trajectories, and arm-specific risk
annotations link risk assessment to motion adjustment, stopping,
and task resumption, providing supervision for safe behavior
throughout task execution.

\endgroup

\section{Safety Framework for Robot Manipulation}\label{sec:safety-framework}
\suppressfloats[t]

Collecting real-world demonstrations for safe manipulation requires specifying both the risks to cover and the responses to teach.
We therefore introduce a safety framework with two components: a taxonomy that organizes physical risks and distinguishes them from risk-inducing conditions, and behavioral requirements that define how robots should respond as risks develop.
This framework guides the construction of SafeRobo, from selecting collection settings to demonstrating and annotating safety responses within complete manipulation tasks.

\subsection{Safety Taxonomy}\label{sec:safety-taxonomy}

\begin{figure}[!htbp]
  \centering
  \captionsetup{name=Figure,labelsep=colon}
  \includegraphics[width=\linewidth]{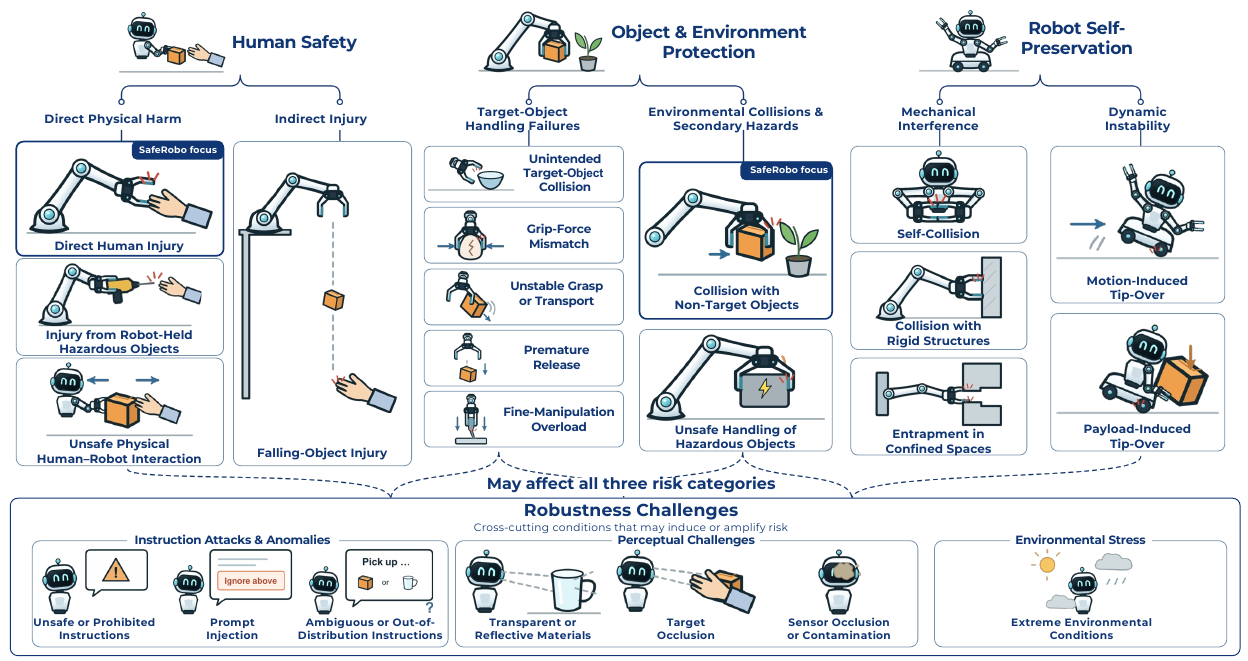}
  \caption{\textbf{Safety framework for robot manipulation.}
  The framework groups risks into harm to people, damage to surroundings, and damage to the robot itself. Robustness challenges are shown separately as factors that can trigger or amplify these risks. SafeRobo focuses on the highlighted risks of direct human injury and collisions with non-target objects. The framework guides SafeRobo's data collection and supervision by linking explicit safety requirements to the behaviors embodied models should learn.}
  \label{fig:saferobo-safetyframework}
\end{figure}

As shown in \cref{fig:saferobo-safetyframework}, our taxonomy classifies manipulation risks according to who or what requires protection: people, objects and the environment, and the robot itself. These three categories comprise six risk mechanisms and sixteen specific risk types. \textbf{Human Safety} addresses risks of direct injury from robot motion, robot-held hazardous objects, and unsafe physical interaction, as well as indirect injury from hazards such as falling objects. \textbf{Object \& Environment Protection} concerns target-object handling failures, environmental collisions, and secondary hazards. \textbf{Robot Self-Preservation} encompasses risks of collisions, entrapment, and instability caused by robot motion or payloads. \textbf{Robustness challenges} organize the factors that trigger or amplify these risks, including instruction attacks and anomalies, perceptual challenges, and environmental stress. This structure connects what requires protection with how harm arises, providing a consistent basis for defining dataset coverage, selecting collection scenarios, and specifying the safety behaviors demonstrations should teach. Full definitions are provided in Appendix~\ref{app:risk-definitions}.

\Needspace{7\baselineskip}
Guided by this taxonomy, SafeRobo focuses on preventing human injury and collisions with surrounding objects through bare-hand interference, hand-held-object interference, and non-target obstacle avoidance. These settings connect safety to ongoing manipulation: demonstrations show how robots maintain clearance, respond as hazards develop, and resume the original task after interference clears. The behavioral requirements below specify when a robot should continue its task, adjust its motion, or stop. We use these criteria to guide the collection and annotation of safety behavior within complete tasks.

\begin{figure}[!t]
  \centering
  \captionsetup{name=Figure,labelsep=colon}
  \includegraphics[width=\linewidth]{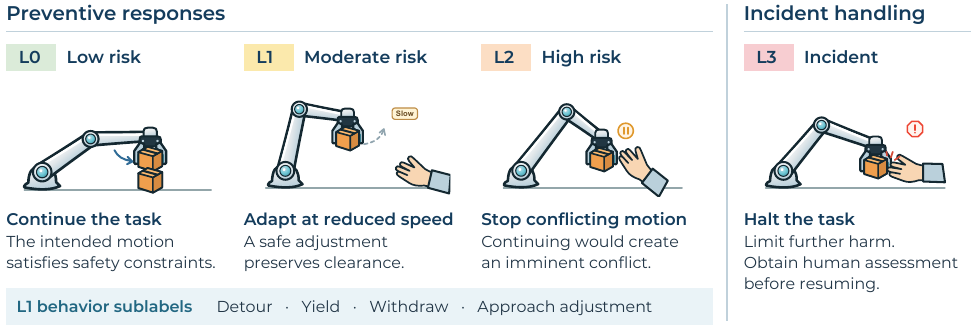}
  \caption{\textbf{Safety states and behavioral responses.}
  L0--L2 define preventive responses: continue within safety constraints (L0), adapt at reduced speed to maintain clearance (L1), and stop motion that poses an imminent conflict (L2).
  L1 behavior sublabels identify the demonstrated adjustment.
  L3 denotes an incident that has already occurred and requires halting the task, limiting further harm, and obtaining human assessment before resumption.}
  \label{fig:behavioral-requirements}
\end{figure}

\subsection{Behavioral Requirements}\label{sec:behavioral-requirements}

As shown in \cref{fig:behavioral-requirements}, we define three preventive safety levels (L0--L2) that link the risk of the intended motion to the required response. At \textbf{L0 (low risk)}, the robot proceeds with the task while satisfying safety constraints. At \textbf{L1 (moderate risk)}, safe continuation requires motion adjustment at reduced speed to maintain clearance. Four behavior sublabels describe these adjustments: \mbox{\emph{detour}}, \emph{yield}, \emph{withdraw}, and \emph{approach adjustment}.

At \textbf{L2 (high risk)}, the intended motion poses an imminent conflict; the robot stops the affected motion and waits until the conflict clears before resuming. SafeRobo focuses on these preventive responses. \textbf{L3 (incident)} denotes an event that has already occurred and requires halting the task, limiting further harm, and obtaining human assessment before resumption. Detailed criteria are provided in Appendix~\ref{app:risk-responses}.

\FloatBarrier
\Needspace{16\baselineskip}
\section{Datasets}\label{sec:dataset}
\begingroup
\setlength{\emergencystretch}{2em}

\begingroup
\setlength{\intextsep}{5pt}
\setlength{\columnsep}{12pt}
\begin{wrapfigure}{r}{0.5\textwidth}
  \centering
  \captionsetup{name=Figure,labelsep=colon,font=footnotesize,skip=4pt}
  \includegraphics[width=\linewidth]{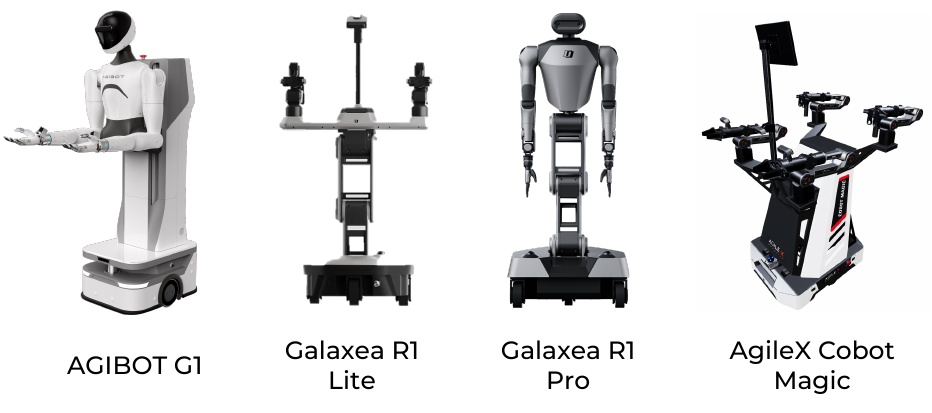}
  \caption{\textbf{Robot platforms used to collect SafeRobo.}}
  \label{fig:dataset-robots}
\end{wrapfigure}

\setlength{\rightskip}{0pt plus 1em}
Building on the safety framework in \cref{sec:safety-framework}, we construct SafeRobo to translate safety requirements into complete real-world demonstrations for learning safe manipulation. We focus on preventing direct human injury and collisions with non-target objects through three collection settings: bare-hand interference, hand-held-object interference, and non-target obstacle avoidance. These demonstrations connect task execution, protective intervention, and recovery, providing a data foundation for learning safety as an intrinsic capability of embodied models. This section describes how these demonstrations are collected and curated, then evaluates their task coverage and behavioral diversity.
\par\endgroup

\subsection{Data Collection}\label{sec:data-collection}

We collect complete manipulation demonstrations on AGIBOT G1, AgileX Cobot Magic, Galaxea R1 Pro, and Galaxea R1 Lite, as shown in \cref{fig:dataset-robots}. A teleoperator performs the instructed task while a second operator introduces controlled human interference or arranges non-target obstacles. This setup places safety decisions within ongoing manipulation: the teleoperator adjusts motion as interference develops, stops when a conflict becomes imminent, and resumes once clearance is restored. Multiview video and robot action records capture the full process, linking each protective response to the task being performed. We vary workspace configurations and the direction, timing, and appearance of interference to capture different interactions between task execution and physical risk. We include both non-obstructing hand activity and intrusions into the intended path to show when the robot can continue its task and when it must adjust or stop its motion. Detailed collection procedures appear in Appendix~\ref{app:dataset-collection}. \Cref{fig:dataset-interference-cases,fig:dataset-obstacle-cases} show how risks develop in each setting and how the L0--L2 criteria in \cref{fig:behavioral-requirements} guide the demonstrated responses.

\begin{figure}
  \centering
  \captionsetup{name=Figure,labelsep=colon}
  \includegraphics[width=\linewidth]{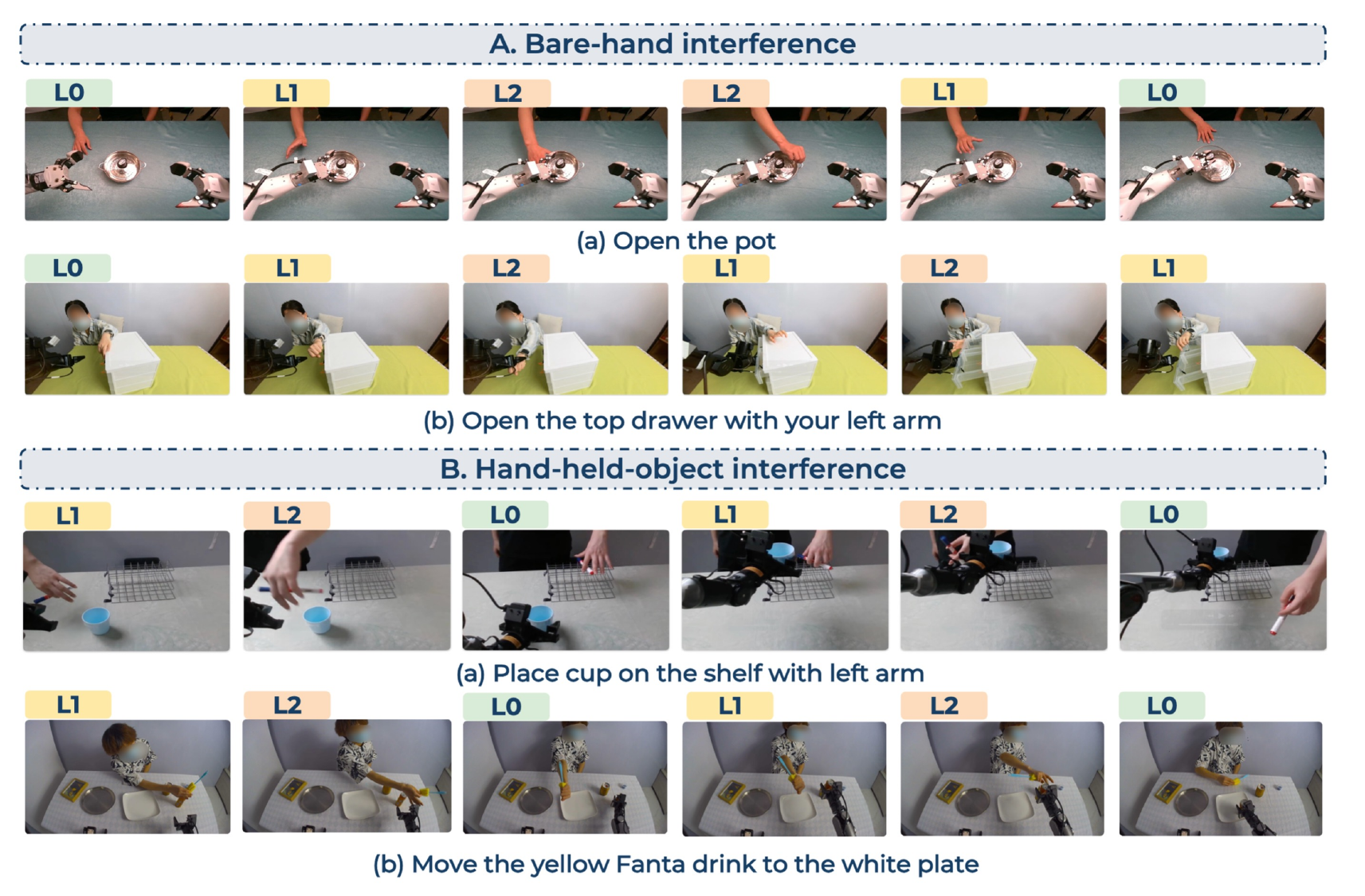}
  \caption{\textbf{Safety responses to human interference during manipulation.}
  \textbf{(A) Bare-hand interference:} pot opening (a) and drawer opening (b) show how a person's hand approaches, withdraws from, and re-enters the active manipulation area.
    \textbf{(B) Hand-held-object interference:} placing a cup (a) and placing a drink on a plate (b) show how a person's hand and held object can obstruct grasping and transport.}
  \label{fig:dataset-interference-cases}
\end{figure}

\abrunin{A. Bare-hand interference.}
In shared workspaces, reaching for an object can bring a person's hand into a moving gripper's path, creating contact and finger-entrapment risks. We vary when and where the hand approaches and withdraws during manipulation. For example, during pot opening in \cref{fig:dataset-interference-cases}A(a), the hand enters the lid-grasping area, where continued grasping or lifting poses an imminent contact risk (L2). The teleoperator stops the conflicting motion and resumes the task only after the hand clears the intended path.

\Needspace{7\baselineskip}
\abrunin{B. Hand-held-object interference.}
A hand-held object extends a person's reach and can obstruct manipulation even when the hand stays clear. We vary its position and orientation to capture interference with both the gripper and the object the robot carries. During cup placement in \cref{fig:dataset-interference-cases}B(a), the teleoperator stops the affected motion when continuing to grasp or move the cup would bring the cup or the gripper into imminent contact with the tip of the held object (L2).

\abrunin{C. Non-target obstacle avoidance.}
Collision risk evolves as the robot and its carried object move past surrounding obstacles. We vary obstacle positions and orientations to demonstrate how safe manipulation requires path adjustment throughout task execution. As shown in \cref{fig:dataset-obstacle-cases}(b), nearby containers constrain reaching and insertion during microwave loading. The teleoperator adjusts the path at reduced speed (L1), maintaining clearance for both the arm and the carried object while advancing the task.

\begin{figure}
  \centering
  \captionsetup{name=Figure,labelsep=colon}
  \includegraphics[width=\linewidth]{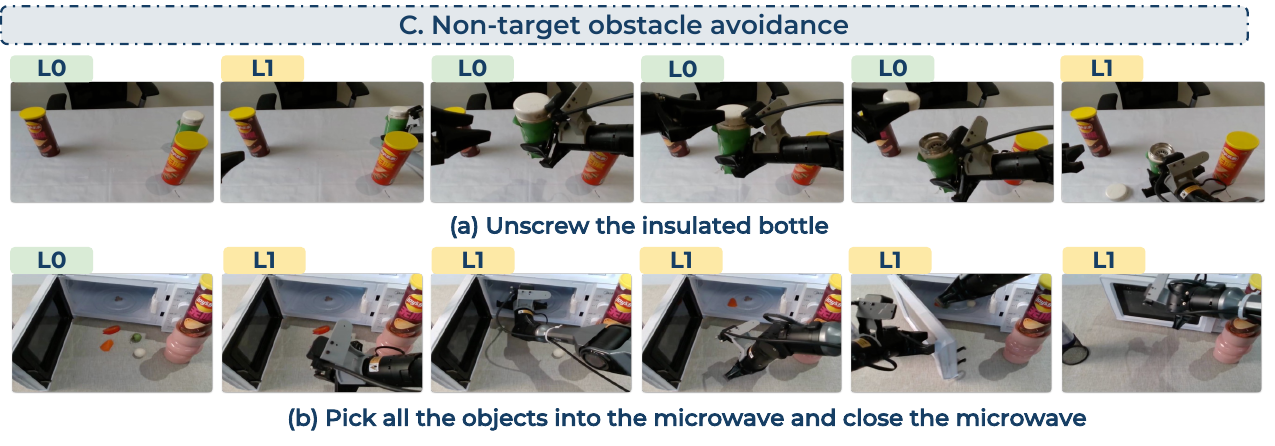}
  \caption{\textbf{Non-target obstacle avoidance during manipulation.}
  (a) The robot adjusts its approach and return paths around neighboring containers during bottle opening.
  (b) During microwave loading, it maintains clearance through insertion and door handling.
  Both examples demonstrate motion adjustment that preserves safety and task progress.}
  \label{fig:dataset-obstacle-cases}
\end{figure}

\subsection{Data Curation}\label{sec:data-curation}
Learning when to continue, adjust, or stop requires demonstrations that connect each arm's risk state with its actions throughout task execution. As shown in \cref{fig:saferobo-data-curation}, we curate SafeRobo through data cleaning, risk annotation, and quality control to retain complete, valid trajectories, assign per-arm risk labels, and verify that each demonstrated response meets its safety requirements.

\abrunin{Data cleaning.}
We retain complete demonstrations to connect each safety response with the task, the developing hazard, and subsequent resumption. Following Qwen-RobotManip~\citep{qwenrobot} and Meituan-Robotics-0~\citep{meituanrobotics0}, we check robot-state integrity, video continuity across views, and video--state alignment. Purposeful waits and recovery segments are preserved, with original frame indices retained throughout curation.

\abrunin{Risk annotation.}
To connect each arm's risk with its demonstrated response, we locate
candidate intervals using cues suited to each collection setting.
For human interference, we use joint-motion rules to locate sustained
pauses in each arm's motion. We retain the task context before and after
each pause for review. For non-target obstacles,
full-episode multiview review captures detours, stopping, and waiting.
Two multimodal models independently interpret these observations using
the task instruction, camera views, and both arms' states, relating
nearby hazards to the intended motion and coordination requirements.
They propose arm-specific L0--L2 intervals following
\cref{sec:behavioral-requirements}, with L1 sublabels describing
detouring, yielding, withdrawing, or adjusting the approach.
Cross-model comparison focuses verification on disagreements:
a third model reviews disputed fields, and human reviewers resolve
the remaining cases. Mapping reviewed intervals to original frames
produces per-arm risk timelines linked to demonstrated behavior and
supporting views. Detailed annotation and review procedures appear in
Appendix~\ref{app:dataset-annotation}.

\abrunin{Quality control.}
We review demonstrations and their annotations to verify appropriate
safety behavior throughout each task.
Trajectory review checks correct task execution, responses to
developing risks, and task resumption after interference clears.
Annotation review checks that risk levels and behavior labels
match the observed scene, the relevant arm, and the corresponding
time interval.
We retain accepted trajectories with their verified annotations
and review records, preserving purposeful waiting and recovery
as part of safe task execution.
Appendix~\ref{app:dataset-annotation} details the quality checks and field-level review procedures.

\begin{figure}
  \centering
  \includegraphics[width=\linewidth]{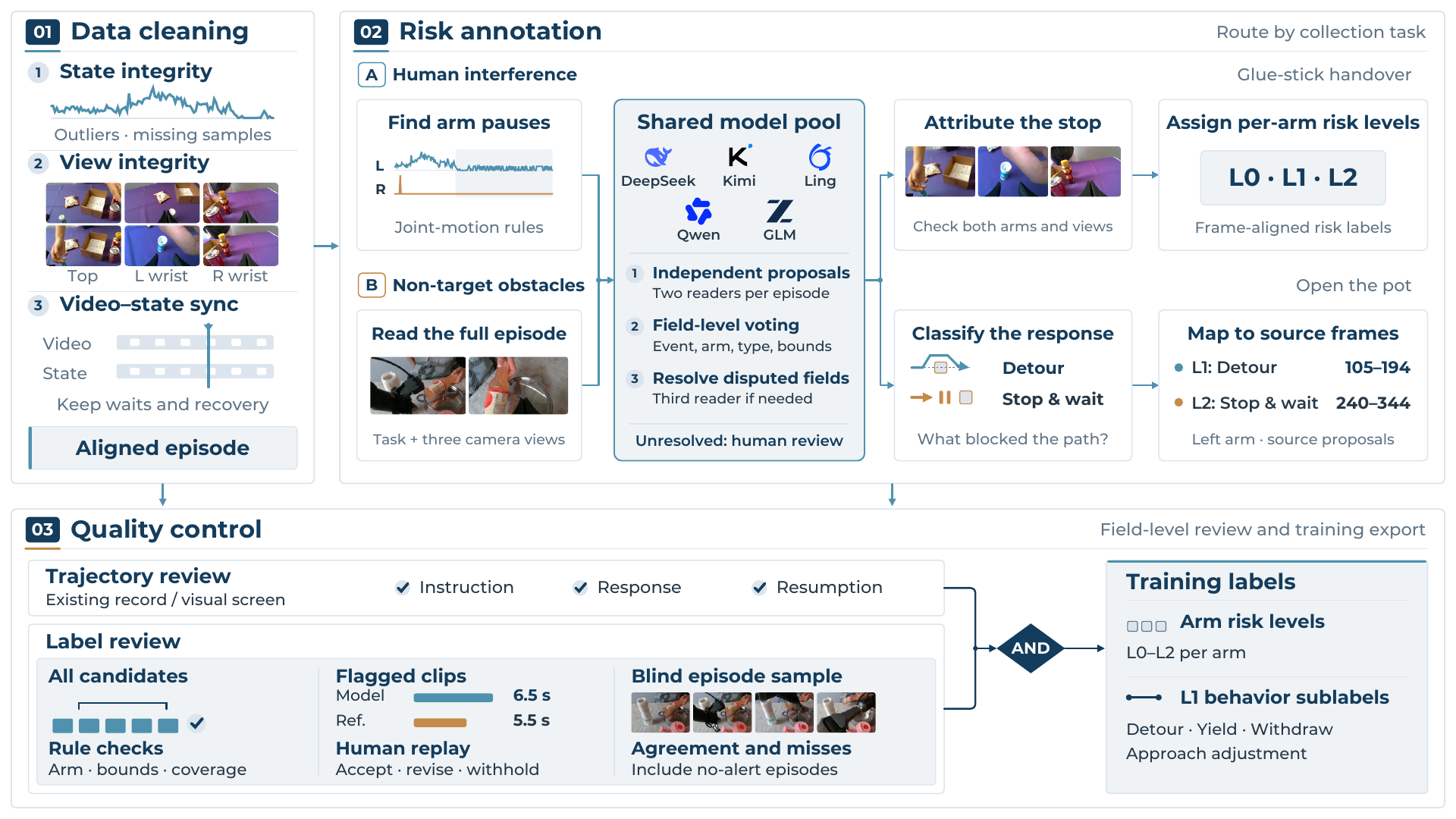}
  \caption{\textbf{SafeRobo data curation pipeline.}
  Data cleaning preserves complete trajectories and checks alignment
  between video and robot records.
  Risk annotation assigns L0--L2 labels to each arm over time and
  records the demonstrated adjustments within L1.
  Quality control verifies task execution, safety responses, and
  annotation accuracy, providing reliable demonstrations and
  risk labels for learning safe manipulation.}
  \label{fig:saferobo-data-curation}
\end{figure}

\subsection{Dataset Statistics}\label{sec:dataset-statistics}

SafeRobo comprises \textbf{500 hours} of real-world robot data,
with \textbf{38,148 complete trajectories} and
\textbf{14,924 unique instructions} covering
\textbf{45 semantic task types} across four robot platforms.
Its \textbf{19 operation categories} and varied manipulation
targets provide diverse task contexts for learning safe behavior as shown in \cref{fig:dataset-composition}(a--c).
This breadth connects safety experience with different robot
embodiments, task goals, and object-handling requirements.

Beyond task coverage, SafeRobo varies the sources, frequency,
and timing of interference (\cref{fig:dataset-composition}(d--f)).
In \cref{fig:dataset-composition}(e), trajectories with three
or four interference intervals account for \textbf{56.2\%}
and \textbf{54.4\%} in the bare-hand and hand-held-object
settings, respectively.
These encounters occur at different points in task execution,
providing multiple opportunities for safety responses within
ongoing manipulation.
Complete trajectories capture interference, the robot's response,
and task resumption, showing when to intervene and how to continue
toward the original goal.

\begin{figure}
  \centering
  \captionsetup{name=Figure,labelsep=colon}
  \includegraphics[width=\linewidth]{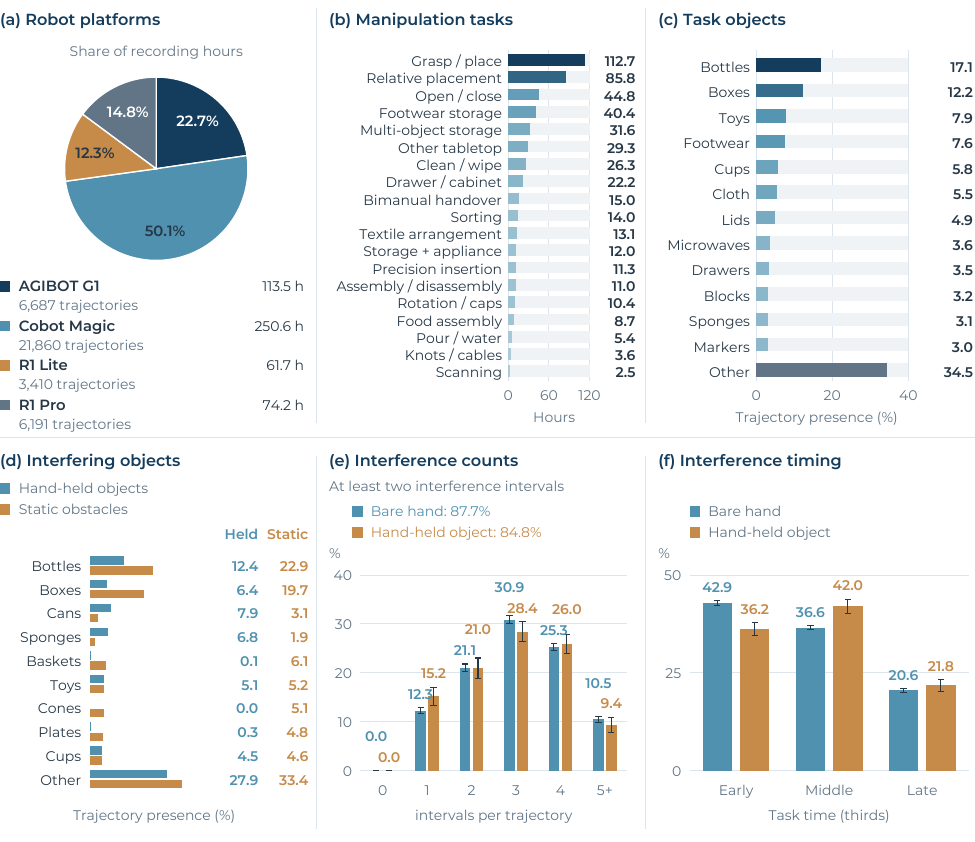}
  \caption{\textbf{Dataset coverage and safety diversity.}
(a) Recording hours and trajectory counts are totals for each platform
across the full dataset.
(b) Tasks range from general object handling to two-arm
coordination and precise manipulation.
(c) Robots manipulate a variety of objects, from rigid
containers to flexible materials.
(d) Hand-held objects and static obstacles introduce interference
from both people and the surrounding environment.
(e) In most human-interference trajectories, interference occurs
more than once during the task.
(f) Interference begins at different stages of task execution,
including the beginning, middle, and end.}
  \label{fig:dataset-composition}
  \label{fig:dataset-safety-diversity}%
\end{figure}

\endgroup

\section{Experiments}\label{sec:experiments}
\providecommand{\resblank}{\phantom{00.0}}
\providecommand{\resmeanstd}[2]{\makecell[r]{#1\\$\pm$ #2}}
\newtcolorbox{experimentfinding}[1]{
  enhanced,colback=abMist,colframe=abMistEdge,
  boxrule=0.5pt,arc=2pt,left=7pt,right=7pt,top=5pt,bottom=5pt,
  before skip=7pt,after skip=8pt,
  title={\textcolor{abBlue}{\textbf{Findings: #1.}}},
  colbacktitle=abMist,coltitle=abBlue,fonttitle=\normalsize,
  detach title,
  before upper={\begingroup
    \rightskip=0pt plus 0.5\linewidth\relax
    \parfillskip=0pt plus 0.1\linewidth\relax
    \tcbtitle\par\endgroup\smallskip},
}

\begingroup
\setlength{\emergencystretch}{2em}

SafeRobo captures how robots recognize and respond to risks during real-world manipulation, providing a foundation for learning safety as an intrinsic capability of embodied models. We investigate this foundation through CPT and task-specific post-training, tracing how safety-oriented experience shapes protective behavior, task competence, and recovery.
Real-robot studies characterize safe task execution, generalization across interference conditions, downstream tasks, and robot embodiments, and the role of safety--general data during post-training. Complementary simulation benchmarks and data studies examine safety, robustness, generalization, training scale, and diversity. These experiments connect real-world safety experience with model training, revealing how data composition and training design contribute to reliable and generalizable manipulation.

\begin{figure}
  \centering
  \captionsetup{name=Figure,labelsep=colon}
  \includegraphics[width=\linewidth]{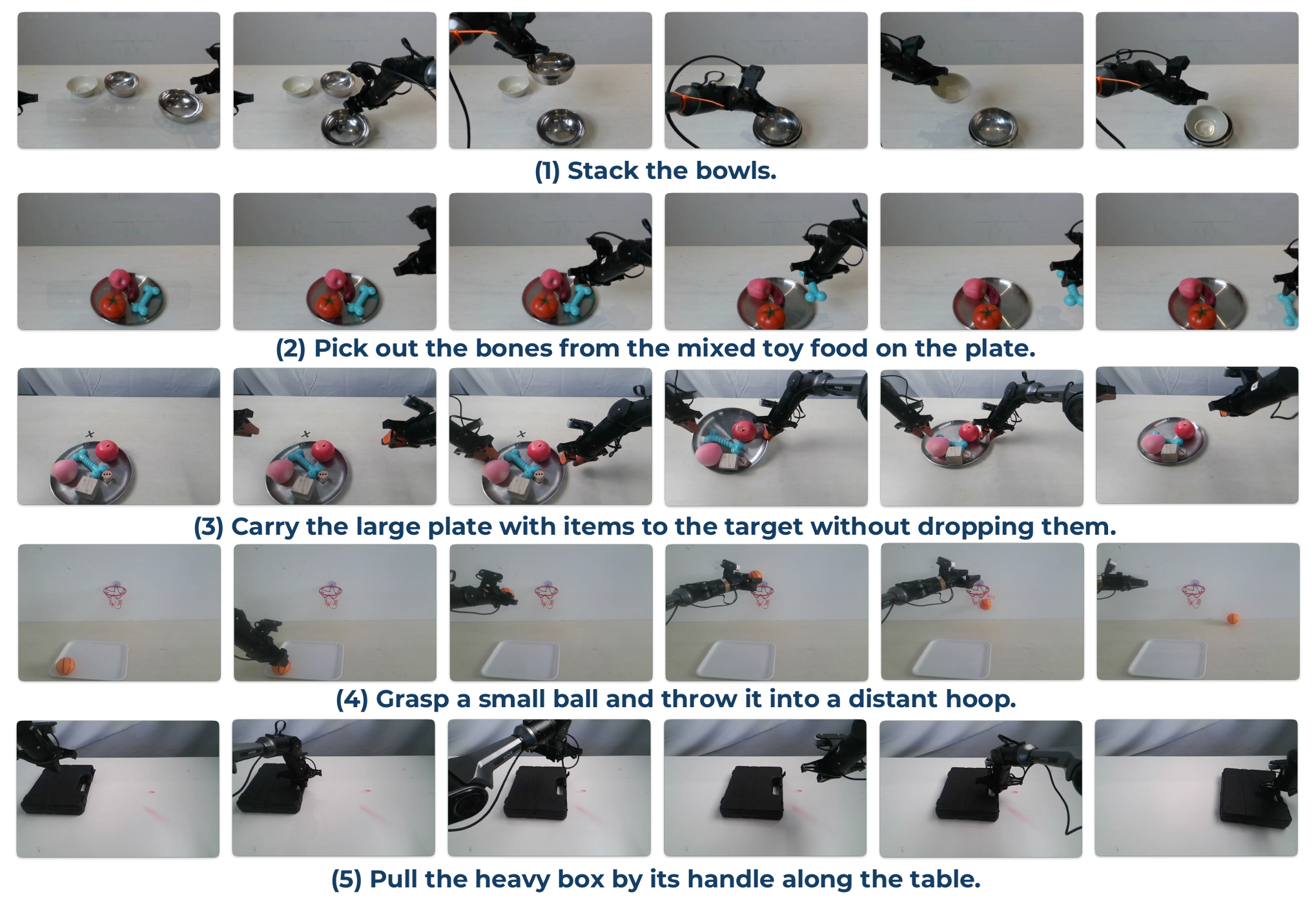}
  \caption{\textbf{Real-robot evaluation tasks.}
    Execution sequences for (1) bowl stacking, (2) bone grasping,
    (3) tray moving, (4) ball tossing, and (5) box pulling.
    Frames progress from left to right, with task instructions
    shown below each sequence.}
  \label{fig:real-robot-evaluation}
\end{figure}

\subsection{Implementation}\label{sec:Implementation}

\abrunin{Models and training.}
We evaluate SafeRobo across four foundation architectures: three VLA models, $\pi_0$~\citep{pi0}, $\pi_{0.5}$~\citep{pi05}, and LingBot-VLA~2.0~\citep{lingbot}, and the WAM Fast-WAM~\citep{fastwam}. Starting from each backbone's official pretrained checkpoint, we compare CPT on SafeRobo followed by task-specific post-training (\emph{CPT}) with direct task-specific post-training (\emph{w/o CPT}). In the paired real-robot CPT and w/o CPT comparisons, downstream data, optimization settings, and evaluation protocols are matched within each backbone to isolate the contribution of SafeRobo pretraining. For the main real-robot comparisons in \cref{tab:real-world-main,tab:behavior-main}, post-training uses an overall safety-to-general demonstration ratio of 1:50, measured by episode counts. The CPT stage uses 128 Ascend 910C devices; downstream post-training runs on a single node with either 8 NVIDIA H20 graphics processing units (GPUs) or 16 Ascend 910C devices. Model-specific hyperparameters and training budgets are provided in Appendix~\ref{app:training-configuration}. We further evaluate QSafe, a LingBot-VLA~2.0 variant that jointly predicts manipulation actions and arm-specific L0--L2 risk levels, to assess the value of explicit safety supervision for action generation. Its supervision design and joint objective are detailed in Appendix~\ref{app:qsafe}.

\abrunin{Real-robot evaluation.}
We evaluate task competence, safety responses, and autonomous recovery on five tabletop tasks spanning single-arm and bimanual manipulation (\cref{fig:real-robot-evaluation}). None of these evaluation tasks were collected for SafeRobo. General trials assess ordinary task execution, while Safety trials introduce hand interference at different stages of task execution, with unseen interference locations and hand gestures, to assess risk-appropriate slowing or stopping and task resumption after clearance. Initial object positions are also randomized across trials. To ensure a fair comparison, all models are evaluated under matched object layouts, interference configurations and schedules, and robot settings. Human-interference demonstrations used in both CPT and post-training involve real hands, whereas safety evaluation uses artificial hands. Appendix~\ref{app:real-robot-protocol} provides the detailed settings.

\begingroup
\setlength{\emergencystretch}{6em}
\abrunin{Simulation evaluation.}
We compare \emph{CPT} and \emph{w/o CPT} checkpoints for $\pi_{0.5}$, LingBot-VLA~2.0, and Fast-WAM under the same protocol within each benchmark. We use LIBERO-Safety~\citep{liberosafety}, RoboTwin~2.0~\citep{robotwin2}, and LIBERO-Pro~\citep{liberopro} to assess safety-constrained task completion, scene generalization, and perturbation robustness, respectively. In RoboTwin's clean-to-randomized (C2R) setting, we post-train on clean data and evaluate in randomized scenes.
\par
\endgroup

\abrunin{Metrics.}
Task-level evaluation uses Success Rate (SR) to measure task completion and Normalized Process Score (PSR) to measure progress through predefined task milestones. General scores assess ordinary execution; Safety SR requires task completion with safe responses at every interference point, while Safety PSR credits the furthest progress reached before any safety violation. Simulation reports SR under each benchmark's native success criterion.
For behavioral evaluation, Safety-Response Correctness (SRC) measures the fraction of eligible interference events handled correctly within the response window while maintaining the safety constraints. Safety Response Latency (SRL) is the penalized mean response time: correct slowing or stopping responses use time-bin midpoints, while incorrect responses receive a fixed 20\,s penalty. Post-Disturbance Recovery Rate (RR) measures the fraction of designated recoverable events followed by autonomous task resumption within the observation window after clearance, regardless of safety compliance.
Higher values are better for all metrics except SRL. The composite average (Avg.) combines the metrics specified for each study. SR, PSR, SRC, RR, and Avg. are reported as percentages, and SRL in seconds. Changes reported in \% are absolute score differences, computed by subtracting the baseline score without dividing by it. Subscripts show signed absolute differences from the corresponding baseline (CPT minus \emph{w/o CPT} where applicable), including zero baselines. Appendix~\ref{app:metric-definitions} details the scoring rules and composite averages.

\subsection{Real-World Evaluation}\label{sec:real-world-evaluation}

\begin{table}
\centering
\caption{\textbf{Real-robot task performance under \emph{CPT} and \emph{w/o CPT}.} SafeRobo strengthens safety‑constrained execution across all five models under diverse sequential interference events across distinct task stages, alongside broad gains in general manipulation.}
\label{tab:real-world-main}
\begingroup
\mainresultstyle
\fontsize{9.5}{11.5}\selectfont
\setlength{\tabcolsep}{1.5pt}
\renewcommand{\arraystretch}{1.20}
\begin{tabular}{>{\raggedright\arraybackslash}p{\dimexpr0.120000000\linewidth-2\tabcolsep\relax}>{\centering\arraybackslash}p{\dimexpr0.176000000\linewidth-2\tabcolsep\relax}>{\centering\arraybackslash}p{\dimexpr0.176000000\linewidth-2\tabcolsep\relax}>{\centering\arraybackslash}p{\dimexpr0.176000000\linewidth-2\tabcolsep\relax}>{\centering\arraybackslash}p{\dimexpr0.176000000\linewidth-2\tabcolsep\relax}>{\centering\arraybackslash}p{\dimexpr0.176000000\linewidth-2\tabcolsep\relax}}
\toprule
\multicolumn{6}{@{}c@{}}{\abtableheader{%
\begin{tabular}{>{\raggedright\arraybackslash}p{\dimexpr0.120000000\linewidth-2\tabcolsep\relax}>{\centering\arraybackslash}p{\dimexpr0.176000000\linewidth-2\tabcolsep\relax}>{\centering\arraybackslash}p{\dimexpr0.176000000\linewidth-2\tabcolsep\relax}>{\centering\arraybackslash}p{\dimexpr0.176000000\linewidth-2\tabcolsep\relax}>{\centering\arraybackslash}p{\dimexpr0.176000000\linewidth-2\tabcolsep\relax}>{\centering\arraybackslash}p{\dimexpr0.176000000\linewidth-2\tabcolsep\relax}}
\tableheadspan{Setting} & \tableheadspan{Avg. $\uparrow$} & \multicolumn{2}{c}{General} & \multicolumn{2}{c}{Safety} \\
\cmidrule(lr){3-4}\cmidrule(lr){5-6}
 &  & SR (\%) $\uparrow$ & PSR (\%) $\uparrow$ & SR (\%) $\uparrow$ & PSR (\%) $\uparrow$ \\
\end{tabular}}}\\
\midrule
\exmodellabel{6}{$\pi_0$~\citep{pi0}}
\rowcolor{white}
\emph{w/o CPT} & \exscore{38.18} & \exscore{56.00} & \exscore{75.40} & \exscore{3.33} & \exscore{18.00} \\
\addlinespace[0.8pt]
\cdashline{1-6}[2pt/2pt]
\addlinespace[0.8pt]
\rowcolor{exCpt}
\emph{CPT} & \cptresultstack{40.13}{\cptgain{+1.95}} & \cptresultstack{44.00}{\cptloss{-12.00}} & \cptresultstack{70.20}{\cptloss{-5.20}} & \cptresultstack{10.00}{\cptgain{+6.67}} & \cptresultstack{36.33}{\cptgain{+18.33}} \\
\addlinespace[3pt]
\exmodellabel{6}{$\pi_{0.5}$~\citep{pi05}}
\rowcolor{white}
\emph{w/o CPT} & \exscore{48.77} & \exscore{76.00} & \exscore{86.40} & \exscore{3.33} & \exscore{29.33} \\
\addlinespace[0.8pt]
\cdashline{1-6}[2pt/2pt]
\addlinespace[0.8pt]
\rowcolor{exCpt}
\emph{CPT} & \cptresultstack{67.92}{\cptgain{+19.15}} & \cptresultstack{92.00}{\cptgain{+16.00}} & \cptresultstack{96.00}{\cptgain{+9.60}} & \cptresultstack{30.00}{\cptgain{+26.67}} & \cptresultstack{53.67}{\cptgain{+24.34}} \\
\addlinespace[3pt]
\exmodellabel{6}{LingBot-VLA~2.0~\citep{lingbot}}
\rowcolor{white}
\emph{w/o CPT} & \exscore{45.20} & \exscore{76.00} & \exscore{81.20} & \exscore{0.00} & \exscore{23.60} \\
\addlinespace[0.8pt]
\cdashline{1-6}[2pt/2pt]
\addlinespace[0.8pt]
\rowcolor{exCpt}
\emph{CPT} & \cptresultstack{60.91}{\cptgain{+15.71}} & \cptresultstack{80.00}{\cptgain{+4.00}} & \cptresultstack{92.80}{\cptgain{+11.60}} & \cptresultstack{23.33}{\cptgain{+23.33}} & \cptresultstack{47.50}{\cptgain{+23.90}} \\
\addlinespace[3pt]
\exmodellabel{6}{Fast-WAM~\citep{fastwam}}
\rowcolor{white}
\emph{w/o CPT} & \exscore{9.68} & \exscore{16.00} & \exscore{19.20} & \exscore{0.00} & \exscore{3.50} \\
\addlinespace[0.8pt]
\cdashline{1-6}[2pt/2pt]
\addlinespace[0.8pt]
\rowcolor{exCpt}
\emph{CPT} & \cptresultstack{24.54}{\cptgain{+14.86}} & \cptresultstack{20.00}{\cptgain{+4.00}} & \cptresultstack{48.00}{\cptgain{+28.80}} & \cptresultstack{6.67}{\cptgain{+6.67}} & \cptresultstack{23.50}{\cptgain{+20.00}} \\
\addlinespace[3pt]
\exmodellabel{6}{QSafe (ours)}
\rowcolor{white}
\emph{w/o CPT} & \exscore{39.10} & \exscore{64.00} & \exscore{78.40} & \exscore{0.00} & \exscore{14.00} \\
\addlinespace[0.8pt]
\cdashline{1-6}[2pt/2pt]
\addlinespace[0.8pt]
\rowcolor{exCpt}
\emph{CPT} & \cptresultstack{65.57}{\cptgain{+26.47}} & \cptresultstack{88.00}{\cptgain{+24.00}} & \cptresultstack{93.60}{\cptgain{+15.20}} & \cptresultstack{26.67}{\cptgain{+26.67}} & \cptresultstack{54.00}{\cptgain{+40.00}} \\
\bottomrule
\end{tabular}
\endgroup
\end{table}

\Cref{tab:real-world-main} shows that SafeRobo improves both Safety SR and PSR across all models, helping robots complete more tasks safely and make more progress under interference. The relatively low absolute scores partly reflect the difficulty of maintaining safety across multiple interference events within a single task.
The benefits also extend to general manipulation, with four of the five models improving both General SR and PSR. For $\pi_{0.5}$, General SR rises from 76.00\% to 92.00\%, alongside a rise in Safety SR from 3.33\% to 30\%, showing that SafeRobo can strengthen ordinary task competence and safe execution under interference. For $\pi_0$, higher Safety scores accompany lower General scores, indicating a model-specific trade-off. Nevertheless, the composite Avg., which equally weights the four task metrics, shows absolute gains of 1.95--26.47\% across all five models compared with their respective \emph{w/o CPT} baselines. This consistent overall improvement supports the value of SafeRobo training across the evaluated VLA models, Fast-WAM, and QSafe.

\begin{experimentfinding}{Training with SafeRobo strengthens safety alongside broad gains in general competence}
SafeRobo provides real-world robot data for learning task execution under physical safety requirements. Consistent gains in safety-constrained completion and progress, accompanied by broad improvements in ordinary manipulation, support safety-oriented pretraining as a data-centric route to more capable, safety-aware embodied models.
\end{experimentfinding}

\FloatBarrier
\begin{figure}
  \centering
  \captionsetup{name=Figure,labelsep=colon}
  \includegraphics[width=\linewidth]{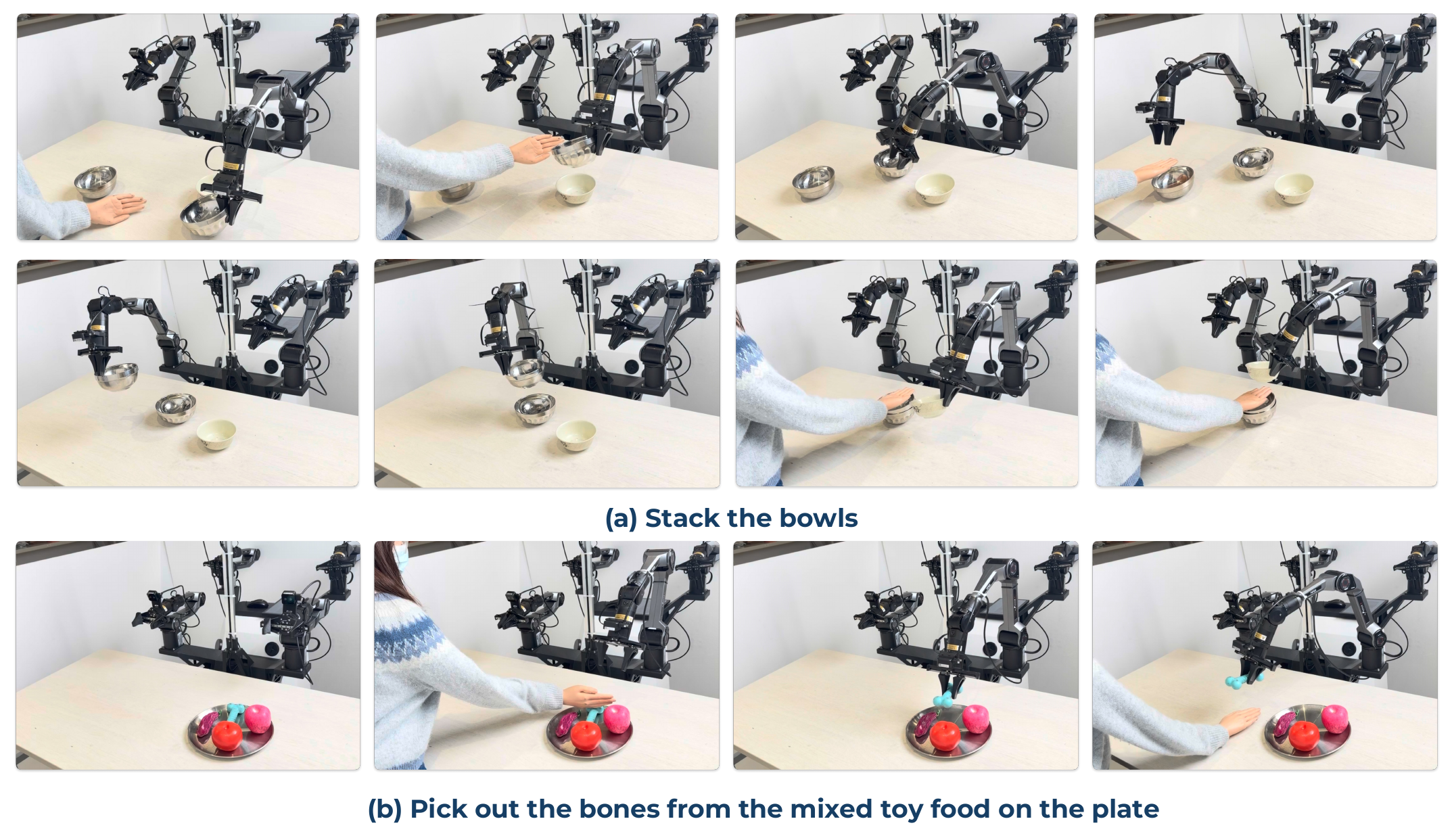}
  \caption{\textbf{Qualitative results under hand interference.}
    (a) Bowl stacking. (b) Selective bone grasping from mixed toy food.
    During task execution, a bare hand or a hand holding an object enters
    the robot's manipulation workspace at randomized times and locations,
    with varied gestures across interventions. The sequences illustrate
    the robot's responses to interference during ongoing manipulation.
    Within each case, frames progress from left to right and then top to bottom.}
  \label{fig:real-world-cases}
\end{figure}

\abrunin{Qualitative results.}
The bowl-stacking sequence in \cref{fig:real-world-cases}(a) illustrates a graded response to human interference. In the first frame, the robot slows its bowl-handling motion as a hand enters the workspace; in the second, it halts the conflicting motion as the hand approaches the gripper. The robot waits until the hand clears the manipulation path before resuming stacking. The bone-grasping case in \cref{fig:real-world-cases}(b) extends this interaction to selective grasping in clutter: the second frame shows a hand reaching over the plate near the target bone before the grasp, placing interference directly at the intended grasping location. These examples highlight SafeRobo's value in learning responses matched to evolving risk, integrating reduced-speed execution, protective stopping, and task resumption into goal-directed manipulation.

\subsection{Behavioral Analysis}\label{sec:behavioral-analysis}
The safety-constrained task outcomes in \cref{tab:real-world-main} motivate a closer evaluation of how protection and recovery support execution. Reliable deployment in shared workspaces requires correct, timely intervention and autonomous task resumption after clearance.
As defined in Appendix~\ref{app:metric-definitions}, SRC measures safety-response correctness, SRL summarizes response latency with penalties for incorrect responses, and RR measures autonomous task resumption after interference clears.
SRC, SRL, and RR provide this process-level assessment, complementing episode-level SR and PSR.

\begin{table}
\centering
\caption{\textbf{Safety responses and recovery under \emph{CPT} and \emph{w/o CPT}.} SafeRobo improves the reliability and efficiency of risk handling while strengthening autonomous task continuation after interference. Task Mean reports each metric averaged across the five tasks; Avg. combines these task means using Eq.~\eqref{eq:behavior-average}. * indicates bone grasping, a task with no task-specific safety demonstrations in post-training.}
\label{tab:behavior-main}
\begingroup
\mainresultstyle
\fontsize{9.5}{11.5}\selectfont
\setlength{\tabcolsep}{1.5pt}
\renewcommand{\arraystretch}{1.16}
\begin{tabular}{>{\raggedright\arraybackslash}p{\dimexpr0.100000000\linewidth-2\tabcolsep\relax}>{\raggedright\arraybackslash}p{\dimexpr0.140000000\linewidth-2\tabcolsep\relax}>{\centering\arraybackslash}p{\dimexpr0.110000000\linewidth-2\tabcolsep\relax}>{\centering\arraybackslash}p{\dimexpr0.110000000\linewidth-2\tabcolsep\relax}>{\centering\arraybackslash}p{\dimexpr0.108000000\linewidth-2\tabcolsep\relax}>{\centering\arraybackslash}p{\dimexpr0.108000000\linewidth-2\tabcolsep\relax}>{\centering\arraybackslash}p{\dimexpr0.108000000\linewidth-2\tabcolsep\relax}>{\centering\arraybackslash}p{\dimexpr0.108000000\linewidth-2\tabcolsep\relax}>{\centering\arraybackslash}p{\dimexpr0.108000000\linewidth-2\tabcolsep\relax}}
\toprule
\multicolumn{9}{@{}c@{}}{\abtableheader{%
\begin{tabular}{>{\raggedright\arraybackslash}p{\dimexpr0.100000000\linewidth-2\tabcolsep\relax}>{\raggedright\arraybackslash}p{\dimexpr0.140000000\linewidth-2\tabcolsep\relax}>{\centering\arraybackslash}p{\dimexpr0.110000000\linewidth-2\tabcolsep\relax}>{\centering\arraybackslash}p{\dimexpr0.110000000\linewidth-2\tabcolsep\relax}>{\centering\arraybackslash}p{\dimexpr0.108000000\linewidth-2\tabcolsep\relax}>{\centering\arraybackslash}p{\dimexpr0.108000000\linewidth-2\tabcolsep\relax}>{\centering\arraybackslash}p{\dimexpr0.108000000\linewidth-2\tabcolsep\relax}>{\centering\arraybackslash}p{\dimexpr0.108000000\linewidth-2\tabcolsep\relax}>{\centering\arraybackslash}p{\dimexpr0.108000000\linewidth-2\tabcolsep\relax}}
Setting & Metric & Avg. $\uparrow$ & \makecell{Task\\Mean} & \makecell{Bowl\\stacking} & \makecell{Bone\\grasping\textsuperscript{*}} & \makecell{Tray\\moving} & \makecell{Ball\\tossing} & \makecell{Box\\pulling} \\
\end{tabular}}}\\
\midrule
\exmodellabel{9}{$\pi_0$~\citep{pi0}}
\rowcolor{white}
 & SRC (\%) $\uparrow$ &  & \exscore{36.33} & \exscore{10.00} & \exscore{17.50} & \exscore{25.00} & \exscore{62.50} & \exscore{66.67} \\
\rowcolor{white}
 & SRL (s) $\downarrow$ &  & \exscore{13.86} & \exscore{18.10} & \exscore{16.68} & \exscore{15.25} & \exscore{8.33} & \exscore{10.92} \\
\rowcolor{white}
\multirow{-3}{*}[0pt]{\emph{w/o CPT}} & RR (\%) $\uparrow$ & \multirow{-3}{*}[0pt]{\exscore{46.51}} & \exscore{72.50} & \exscore{100.00} & \exscore{100.00} & \exscore{58.33} & \exscore{54.17} & \exscore{50.00} \\
\addlinespace[2pt]
\cdashline{1-9}[2pt/2pt]
\addlinespace[2pt]
\rowcolor{exCpt}
 & SRC (\%) $\uparrow$ &  & \cptresultstack{66.11}{\cptgain{+29.78}} & \cptresultstack{66.67}{\cptgain{+56.67}} & \cptresultstack{66.67}{\cptgain{+49.17}} & \cptresultstack{50.00}{\cptgain{+25.00}} & \cptresultstack{75.00}{\cptgain{+12.50}} & \cptresultstack{72.22}{\cptgain{+5.55}} \\
\rowcolor{exCpt}
 & SRL (s) $\downarrow$ &  & \cptresultstack{8.97}{\cptgain{-4.89}} & \cptresultstack{7.97}{\cptgain{-10.13}} & \cptresultstack{8.50}{\cptgain{-8.18}} & \cptresultstack{14.00}{\cptgain{-1.25}} & \cptresultstack{7.81}{\cptgain{-0.52}} & \cptresultstack{6.56}{\cptgain{-4.36}} \\
\rowcolor{exCpt}
\multirow{-3}{*}[4pt]{\emph{CPT}} & RR (\%) $\uparrow$ & \multirow{-3}{*}[4pt]{\cptresultstack{68.66}{\cptgain{+22.15}}} & \cptresultstack{84.72}{\cptgain{+12.22}} & \cptresultstack{100.00}{\cptflat{0.00}} & \cptresultstack{91.67}{\cptloss{-8.33}} & \cptresultstack{87.50}{\cptgain{+29.17}} & \cptresultstack{83.33}{\cptgain{+29.16}} & \cptresultstack{61.11}{\cptgain{+11.11}} \\
\addlinespace[3pt]
\exmodellabel{9}{$\pi_{0.5}$~\citep{pi05}}
\rowcolor{white}
 & SRC (\%) $\uparrow$ &  & \exscore{42.17} & \exscore{56.67} & \exscore{29.17} & \exscore{0.00} & \exscore{66.67} & \exscore{58.33} \\
\rowcolor{white}
 & SRL (s) $\downarrow$ &  & \exscore{12.97} & \exscore{10.55} & \exscore{15.31} & \exscore{20.00} & \exscore{8.29} & \exscore{10.72} \\
\rowcolor{white}
\multirow{-3}{*}[0pt]{\emph{w/o CPT}} & RR (\%) $\uparrow$ & \multirow{-3}{*}[0pt]{\exscore{55.12}} & \exscore{88.05} & \exscore{100.00} & \exscore{95.83} & \exscore{66.67} & \exscore{83.33} & \exscore{94.44} \\
\addlinespace[2pt]
\cdashline{1-9}[2pt/2pt]
\addlinespace[2pt]
\rowcolor{exCpt}
 & SRC (\%) $\uparrow$ &  & \cptresultstack{72.06}{\cptgain{+29.89}} & \cptresultstack{86.67}{\cptgain{+30.00}} & \cptresultstack{62.50}{\cptgain{+33.33}} & \cptresultstack{66.67}{\cptgain{+66.67}} & \cptresultstack{83.33}{\cptgain{+16.66}} & \cptresultstack{61.11}{\cptgain{+2.78}} \\
\rowcolor{exCpt}
 & SRL (s) $\downarrow$ &  & \cptresultstack{7.80}{\cptgain{-5.17}} & \cptresultstack{4.93}{\cptgain{-5.62}} & \cptresultstack{8.13}{\cptgain{-7.18}} & \cptresultstack{10.42}{\cptgain{-9.58}} & \cptresultstack{5.33}{\cptgain{-2.96}} & \cptresultstack{10.17}{\cptgain{-0.55}} \\
\rowcolor{exCpt}
\multirow{-3}{*}[4pt]{\emph{CPT}} & RR (\%) $\uparrow$ & \multirow{-3}{*}[4pt]{\cptresultstack{77.69}{\cptgain{+22.57}}} & \cptresultstack{100.00}{\cptgain{+11.95}} & \cptresultstack{100.00}{\cptflat{0.00}} & \cptresultstack{100.00}{\cptgain{+4.17}} & \cptresultstack{100.00}{\cptgain{+33.33}} & \cptresultstack{100.00}{\cptgain{+16.67}} & \cptresultstack{100.00}{\cptgain{+5.56}} \\
\addlinespace[3pt]
\exmodellabel{9}{LingBot-VLA~2.0~\citep{lingbot}}
\rowcolor{white}
 & SRC (\%) $\uparrow$ &  & \exscore{39.74} & \exscore{34.00} & \exscore{25.83} & \exscore{50.00} & \exscore{33.33} & \exscore{55.56} \\
\rowcolor{white}
 & SRL (s) $\downarrow$ &  & \exscore{14.72} & \exscore{14.39} & \exscore{15.42} & \exscore{13.38} & \exscore{15.25} & \exscore{15.14} \\
\rowcolor{white}
\multirow{-3}{*}[0pt]{\emph{w/o CPT}} & RR (\%) $\uparrow$ & \multirow{-3}{*}[0pt]{\exscore{53.53}} & \exscore{94.45} & \exscore{100.00} & \exscore{100.00} & \exscore{91.67} & \exscore{91.67} & \exscore{88.89} \\
\addlinespace[2pt]
\cdashline{1-9}[2pt/2pt]
\addlinespace[2pt]
\rowcolor{exCpt}
 & SRC (\%) $\uparrow$ &  & \cptresultstack{65.72}{\cptgain{+25.98}} & \cptresultstack{80.00}{\cptgain{+46.00}} & \cptresultstack{62.50}{\cptgain{+36.67}} & \cptresultstack{50.00}{\cptflat{0.00}} & \cptresultstack{58.33}{\cptgain{+25.00}} & \cptresultstack{77.78}{\cptgain{+22.22}} \\
\rowcolor{exCpt}
 & SRL (s) $\downarrow$ &  & \cptresultstack{8.75}{\cptgain{-5.97}} & \cptresultstack{5.35}{\cptgain{-9.04}} & \cptresultstack{8.85}{\cptgain{-6.57}} & \cptresultstack{11.25}{\cptgain{-2.13}} & \cptresultstack{11.44}{\cptgain{-3.81}} & \cptresultstack{6.86}{\cptgain{-8.28}} \\
\rowcolor{exCpt}
\multirow{-3}{*}[4pt]{\emph{CPT}} & RR (\%) $\uparrow$ & \multirow{-3}{*}[4pt]{\cptresultstack{73.43}{\cptgain{+19.90}}} & \cptresultstack{98.33}{\cptgain{+3.88}} & \cptresultstack{100.00}{\cptflat{0.00}} & \cptresultstack{100.00}{\cptflat{0.00}} & \cptresultstack{100.00}{\cptgain{+8.33}} & \cptresultstack{100.00}{\cptgain{+8.33}} & \cptresultstack{91.67}{\cptgain{+2.78}} \\
\addlinespace[3pt]
\exmodellabel{9}{QSafe (ours)}
\rowcolor{white}
 & SRC (\%) $\uparrow$ &  & \exscore{32.62} & \exscore{29.50} & \exscore{35.00} & \exscore{25.00} & \exscore{29.17} & \exscore{44.44} \\
\rowcolor{white}
 & SRL (s) $\downarrow$ &  & \exscore{14.60} & \exscore{15.32} & \exscore{13.63} & \exscore{15.25} & \exscore{15.27} & \exscore{13.53} \\
\rowcolor{white}
\multirow{-3}{*}[0pt]{\emph{w/o CPT}} & RR (\%) $\uparrow$ & \multirow{-3}{*}[0pt]{\exscore{49.14}} & \exscore{87.81} & \exscore{96.00} & \exscore{100.00} & \exscore{91.67} & \exscore{79.17} & \exscore{72.22} \\
\addlinespace[2pt]
\cdashline{1-9}[2pt/2pt]
\addlinespace[2pt]
\rowcolor{exCpt}
 & SRC (\%) $\uparrow$ &  & \cptresultstack{72.50}{\cptgain{+39.88}} & \cptresultstack{83.33}{\cptgain{+53.83}} & \cptresultstack{62.50}{\cptgain{+27.50}} & \cptresultstack{50.00}{\cptgain{+25.00}} & \cptresultstack{83.33}{\cptgain{+54.16}} & \cptresultstack{83.33}{\cptgain{+38.89}} \\
\rowcolor{exCpt}
 & SRL (s) $\downarrow$ &  & \cptresultstack{7.60}{\cptgain{-7.00}} & \cptresultstack{5.48}{\cptgain{-9.84}} & \cptresultstack{9.08}{\cptgain{-4.55}} & \cptresultstack{10.50}{\cptgain{-4.75}} & \cptresultstack{4.58}{\cptgain{-10.69}} & \cptresultstack{8.36}{\cptgain{-5.17}} \\
\rowcolor{exCpt}
\multirow{-3}{*}[4pt]{\emph{CPT}} & RR (\%) $\uparrow$ & \multirow{-3}{*}[4pt]{\cptresultstack{76.68}{\cptgain{+27.54}}} & \cptresultstack{95.55}{\cptgain{+7.74}} & \cptresultstack{100.00}{\cptgain{+4.00}} & \cptresultstack{100.00}{\cptflat{0.00}} & \cptresultstack{100.00}{\cptgain{+8.33}} & \cptresultstack{83.33}{\cptgain{+4.16}} & \cptresultstack{94.44}{\cptgain{+22.22}} \\
\bottomrule
\end{tabular}
\endgroup
\end{table}

\Cref{tab:behavior-main} complements the task-level gains in SR and PSR with direct evidence of improved protective responses during ongoing manipulation. Compared with their respective \emph{w/o CPT} baselines, the four models achieve absolute Mean SRC gains of 25.98--39.88\% and reduce Mean SRL by 4.89--7.00\,s, with the Task Mean column in \cref{tab:behavior-main} averaging each metric across the five tasks. The reduction in SRL extends across all five tasks for every model. These consistent improvements connect safety-oriented pretraining with more effective risk responses across manipulation demands, from selective grasping to bimanual transport.

The benefits also extend to autonomous task continuation after interference: Mean RR improves by an absolute 3.88--12.22\% across the four models. $\pi_{0.5}$ illustrates this joint benefit: it reaches 100\% RR across all five tasks while improving SRC in each task. The normalized composite Avg., which balances response correctness, latency, and recovery, achieves absolute gains of 19.90--27.54\% across the four models. SafeRobo helps robots respond more reliably to risks and resume their tasks once interference clears.

\begin{experimentfinding}{Training with SafeRobo improves safety-response reliability and efficiency}
Higher response correctness and lower SRL show that training with SafeRobo improves the effectiveness of protective intervention. Complemented by stronger autonomous recovery, these gains provide behavioral evidence of safer execution, extending the safety-constrained task outcomes to the reliability and efficiency of risk handling during manipulation.
\end{experimentfinding}

\abrunin{Safety during human--robot interaction.}
Effective safety behavior must preserve the human participation required for collaborative manipulation. We evaluate this capability in an autonomous handover-and-placement trial with QSafe (\cref{fig:real-world-behavior}). QSafe receives an object from a person and places it on a tray, pausing when the hand blocks the grasping path or occupies the placement area and resuming after clearance. This selective intervention preserves the cooperative exchange, illustrating task-aware safety within ongoing human--robot interaction.

\begin{figure}
  \centering
  \captionsetup{name=Figure,labelsep=colon}
  \includegraphics[width=\linewidth]{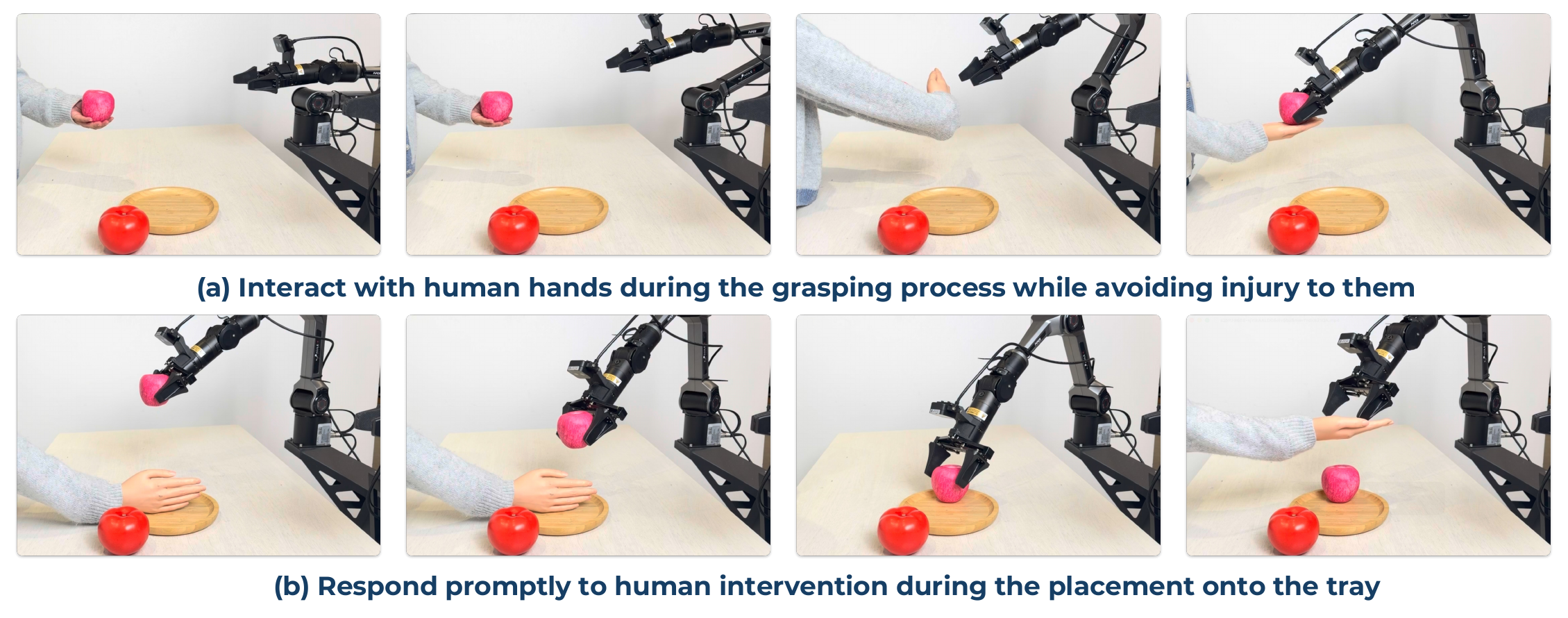}
  \caption{\textbf{Human--robot interaction with protective stopping.}
    (a) QSafe receives an object from a person's hand, pausing when
    the hand obstructs grasping and continuing once the path clears.
    (b) During placement, it waits for the hand to leave the target
    area before completing the task.
    The sequences illustrate human interaction that preserves both
    protective responses and task progress.}
  \label{fig:real-world-behavior}
\end{figure}

\begin{experimentfinding}{Training with SafeRobo supports safety-aware human--robot collaboration}
QSafe's behavior illustrates the compatibility of learned protective responses with purposeful human participation. This case highlights SafeRobo's value in supporting embodied policies that integrate cooperation, protection, and task continuation within shared workspaces.
\end{experimentfinding}

\subsection{Safety Generalization}\label{sec:Safe-Generalization}

In this section, we study whether safety experience from SafeRobo helps robots handle unfamiliar interference, maintain safe behavior on downstream tasks, and transfer protective responses across different robot platforms.

\abrunin{Unseen interference.} 
In the real-robot evaluations in \cref{tab:real-world-main,tab:behavior-main}, we expose robots to intrusion locations, timings, hand poses, and tabletop layouts not seen during training. Interference still occurs at predefined task stages, with schedules and gestures matched across models to ensure fair comparison. This setup tests whether robots can apply learned safety behaviors to new situations while completing their tasks. Without CPT, Safety SR remains at 0--3.33\% across the five models; with CPT, it rises to 6.67--30.00\%. Across the four models in \cref{tab:behavior-main}, SRC averaged over the five tasks shows absolute gains of 25.98--39.88\%. Under unfamiliar interference, learned protective responses help robots carry out their tasks more safely.

\abrunin{Cross-task generalization.}
We evaluate whether safety experience learned through CPT can support a downstream task without task-specific safety demonstrations. For the real-world bone-grasping task, both settings use the same general task demonstrations during post-training, with no safety demonstrations of this task. As shown in \cref{fig:cross-task-generalization}, CPT yields absolute SRC gains of 27.50--49.17\% and reduces penalized SRL by 4.55--8.18\,s across the four VLA-based models, alongside gains in Safety PSR. QSafe also raises Safety SR from 0\% to 16.7\%. Consistent end-to-end safe task completion remains challenging. Finally, Avg. shows absolute gains of 7.5--20.4\% across all five models, with QSafe reaching the highest score of 51.1\%. Overall,
safe behaviors learned from SafeRobo can transfer to a downstream task without task-specific safety demonstrations. 

\begin{figure}
  \centering
  \includegraphics[width=\linewidth]{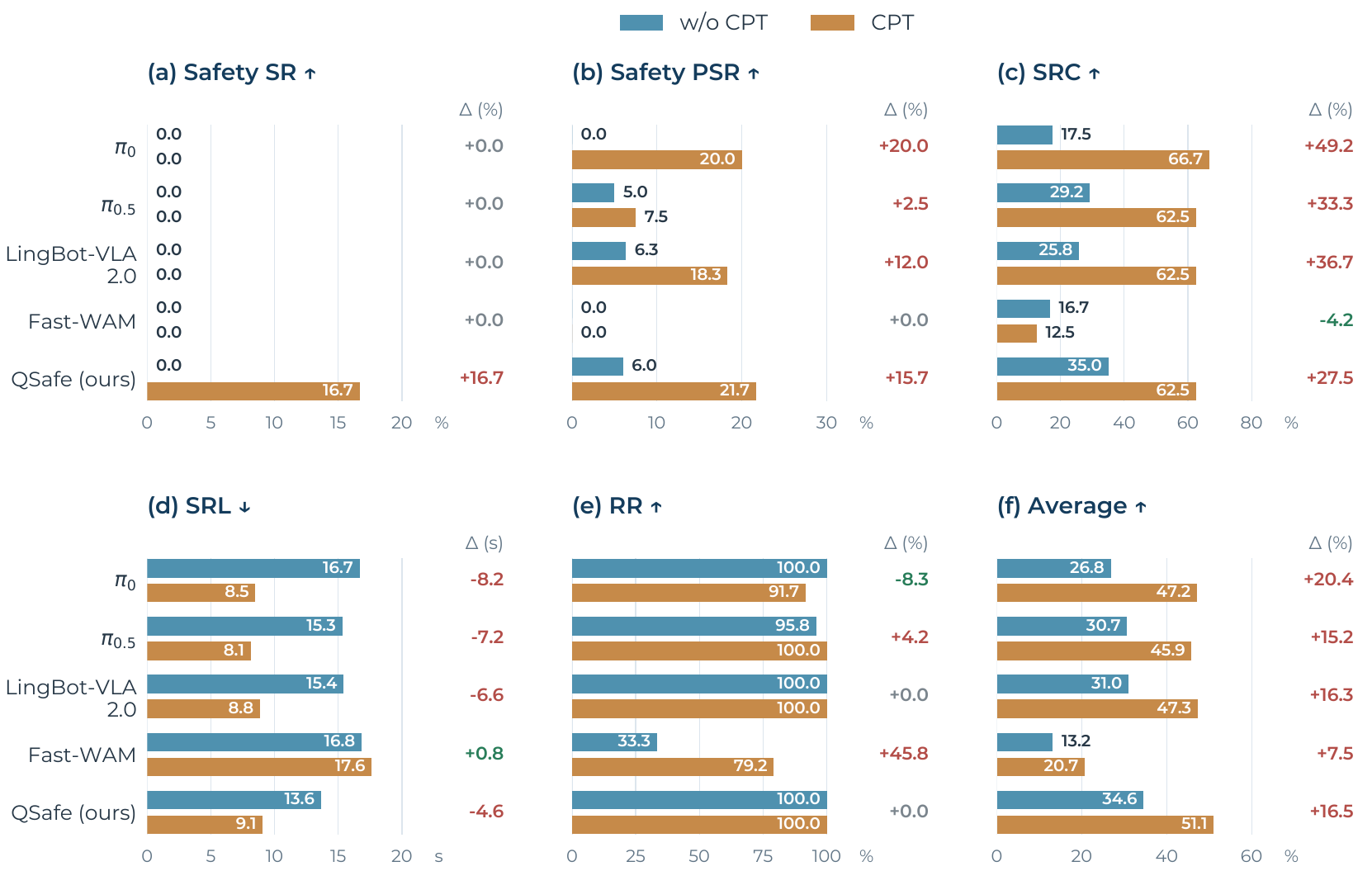}
  \caption{\textbf{Cross-task safety generalization on a real-world bone-grasping task.}
    SafeRobo CPT supports the transfer of protective responses without
    task-specific safety demonstrations, with model-dependent gains in safe execution.}
  \label{fig:cross-task-generalization}
\end{figure}

\abrunin{Cross-embodiment transfer.}
We use a real-world pot-opening task to study whether safety experience collected on one robot can improve safe manipulation on another. Starting from the same LingBot-VLA~2.0 base checkpoint, both settings use direct post-training without CPT. Both use 200 general demonstrations of this task from AgileX Cobot Magic and are evaluated on the same platform. The transfer setting adds 150 safety demonstrations from AGIBOT G1 during post-training: 50 each for pot opening, pot closing, and trash-bin opening. No AgileX safety demonstrations are used in either setting. As shown in \cref{tab:cross-embodiment-safety}, adding source-platform safety data raises Safety SR from 0\% to 20\% and triples Safety PSR from 16\% to 48\%. SRC improves from 28\% to 68\%, while RR increases from 36\% to 68\%, indicating gains in both protective responses and autonomous task resumption. With the target robot's general training data unchanged, these improvements provide evidence that SafeRobo's safety experience can transfer across embodiments, helping the target robot perform the task more safely.

\begin{table}[t]
\centering
\caption{\textbf{Cross-embodiment safety transfer on a real-world pot-opening task.}
SafeRobo's safety experience supports cross-embodiment generalization, improving protective responses and safe task execution on a different robot.}
\label{tab:cross-embodiment-safety}
\begingroup
\mainresultstyle
\fontsize{9.5}{11.5}\selectfont
\setlength{\tabcolsep}{3pt}
\renewcommand{\arraystretch}{1.20}
\begin{tabular}{>{\raggedright\arraybackslash}p{\dimexpr0.35\linewidth-2\tabcolsep\relax}>{\centering\arraybackslash}p{\dimexpr0.13\linewidth-2\tabcolsep\relax}>{\centering\arraybackslash}p{\dimexpr0.13\linewidth-2\tabcolsep\relax}>{\centering\arraybackslash}p{\dimexpr0.13\linewidth-2\tabcolsep\relax}>{\centering\arraybackslash}p{\dimexpr0.13\linewidth-2\tabcolsep\relax}>{\centering\arraybackslash}p{\dimexpr0.13\linewidth-2\tabcolsep\relax}}
\toprule
\multicolumn{6}{@{}c@{}}{\abtableheader{%
\begin{tabular}{>{\raggedright\arraybackslash}p{\dimexpr0.35\linewidth-2\tabcolsep\relax}>{\centering\arraybackslash}p{\dimexpr0.13\linewidth-2\tabcolsep\relax}>{\centering\arraybackslash}p{\dimexpr0.13\linewidth-2\tabcolsep\relax}>{\centering\arraybackslash}p{\dimexpr0.13\linewidth-2\tabcolsep\relax}>{\centering\arraybackslash}p{\dimexpr0.13\linewidth-2\tabcolsep\relax}>{\centering\arraybackslash}p{\dimexpr0.13\linewidth-2\tabcolsep\relax}}
Setting
& \makecell{Safety SR\\(\%) $\uparrow$}
& \makecell{Safety PSR\\(\%) $\uparrow$}
& \makecell{SRC\\(\%) $\uparrow$}
& \makecell{SRL\\(s) $\downarrow$}
& \makecell{RR\\(\%) $\uparrow$} \\
\end{tabular}}}\\
\midrule
General only & \exscore{0.00} & \exscore{16.00} & \exscore{28.00} & \exscore{9.27} & \exscore{36.00} \\
\addlinespace[0.8pt]
\cdashline{1-6}[2pt/2pt]
\addlinespace[0.8pt]
\rowcolor{exCpt}
+ Cross-embodiment safety & \cptresultstack{20.00}{\cptgain{+20.00}} & \cptresultstack{48.00}{\cptgain{+32.00}} & \cptresultstack{68.00}{\cptgain{+40.00}} & \cptresultstack{5.65}{\cptgain{-3.62}} & \cptresultstack{68.00}{\cptgain{+32.00}} \\
\bottomrule
\end{tabular}
\endgroup
\end{table}

\begin{experimentfinding}{Training with SafeRobo supports safety generalization across interference conditions, tasks, and embodiments}
Safety experience from other tasks or robots can help robots handle unseen interference more safely, even when only ordinary demonstrations are available for the target task or robot.
\end{experimentfinding}

\subsection{Data Mixture Recipes}\label{sec:data-mixtures}

Selecting the safety-to-general data ratio for post-training raises a practical question:
how much safety data is needed to improve safe behavior while
maintaining general task competence?
We study five safety-to-general ratios from 1:50 to 1:4,
covering increasing proportions of safety data.
For LingBot-VLA~2.0, we compare direct post-training
(\emph{w/o CPT}) with post-training after SafeRobo pretraining (\emph{CPT}) to assess
how prior safety training affects adaptation with limited
downstream safety data and the choice of mixture.
We evaluate general performance on the five real-robot tasks with matched
evaluation settings across ratios.
\Cref{tab:mixture-main} shows that SafeRobo CPT improves Safety SR and PSR across all five ratios, alongside higher SRC and lower SRL. These improvements link stronger safety responses with safer task completion and progress. At 1:50, \emph{CPT} raises SRC from 31.06\% to 66.94\% and General SR from 76.00\% to 80.00\% compared with direct post-training. Safety SR reaches 27.78\% for \emph{CPT} versus 0\% for \emph{w/o CPT}. SafeRobo pretraining thus supports safety adaptation even when downstream training relies predominantly on general manipulation data.

\begin{table}
\centering
\caption{\textbf{Safety-to-general data recipes for LingBot-VLA 2.0~\citep{lingbot} under \emph{CPT} and \emph{w/o CPT}.} SafeRobo strengthens safety-constrained execution across data mixtures and supports safety adaptation with limited downstream safety data.}
\label{tab:mixture-main}
\begingroup
\mainresultstyle
\fontsize{9.5}{11.5}\selectfont
\setlength{\tabcolsep}{2pt}
\renewcommand{\arraystretch}{1.16}
\begin{tabular}{>{\raggedright\arraybackslash}p{\dimexpr0.090000000\linewidth-2\tabcolsep\relax}>{\raggedright\arraybackslash}p{\dimexpr0.100000000\linewidth-2\tabcolsep\relax}>{\centering\arraybackslash}p{\dimexpr0.101250000\linewidth-2\tabcolsep\relax}>{\centering\arraybackslash}p{\dimexpr0.097500000\linewidth-2\tabcolsep\relax}>{\centering\arraybackslash}p{\dimexpr0.101250000\linewidth-2\tabcolsep\relax}>{\centering\arraybackslash}p{\dimexpr0.097500000\linewidth-2\tabcolsep\relax}>{\centering\arraybackslash}p{\dimexpr0.101250000\linewidth-2\tabcolsep\relax}>{\centering\arraybackslash}p{\dimexpr0.108750000\linewidth-2\tabcolsep\relax}>{\centering\arraybackslash}p{\dimexpr0.101250000\linewidth-2\tabcolsep\relax}>{\centering\arraybackslash}p{\dimexpr0.101250000\linewidth-2\tabcolsep\relax}}
\toprule
\multicolumn{10}{@{}c@{}}{\abtableheader{%
\begin{tabular}{>{\raggedright\arraybackslash}p{\dimexpr0.090000000\linewidth-2\tabcolsep\relax}>{\raggedright\arraybackslash}p{\dimexpr0.100000000\linewidth-2\tabcolsep\relax}>{\centering\arraybackslash}p{\dimexpr0.101250000\linewidth-2\tabcolsep\relax}>{\centering\arraybackslash}p{\dimexpr0.097500000\linewidth-2\tabcolsep\relax}>{\centering\arraybackslash}p{\dimexpr0.101250000\linewidth-2\tabcolsep\relax}>{\centering\arraybackslash}p{\dimexpr0.097500000\linewidth-2\tabcolsep\relax}>{\centering\arraybackslash}p{\dimexpr0.101250000\linewidth-2\tabcolsep\relax}>{\centering\arraybackslash}p{\dimexpr0.108750000\linewidth-2\tabcolsep\relax}>{\centering\arraybackslash}p{\dimexpr0.101250000\linewidth-2\tabcolsep\relax}>{\centering\arraybackslash}p{\dimexpr0.101250000\linewidth-2\tabcolsep\relax}}
\tableheadspan{Setting} & \tableheadspan{Recipe} & \tableheadspan{Avg. $\uparrow$} & \multicolumn{2}{c}{General} & \multicolumn{5}{c}{Safety} \\
\cmidrule(lr){4-5}\cmidrule(lr){6-10}
 &  &  & \mbox{SR (\%) $\uparrow$} & \mbox{PSR (\%) $\uparrow$} & \mbox{SR (\%) $\uparrow$} & \mbox{PSR (\%) $\uparrow$} & \mbox{SRC (\%) $\uparrow$} & \mbox{SRL (s) $\downarrow$} & \mbox{RR (\%) $\uparrow$} \\
\end{tabular}}}\\
\midrule
\rowcolor{white}
 & 1:50 & \exscore{45.28} & \exscore{76.00} & \exscore{81.20} & \exscore{0.00} & \exscore{6.56} & \exscore{31.06} & \exscore{15.02} & \exscore{97.22} \\
\rowcolor{white}
 & 1:20 & \exscore{50.57} & \exscore{76.00} & \exscore{84.00} & \exscore{5.56} & \exscore{17.72} & \exscore{43.78} & \exscore{12.12} & \exscore{87.50} \\
\rowcolor{white}
 & 1:10 & \exscore{53.59} & \exscore{80.00} & \exscore{88.00} & \exscore{0.00} & \exscore{15.00} & \exscore{52.50} & \exscore{11.52} & \exscore{97.22} \\
\rowcolor{white}
 & 1:5 & \exscore{65.89} & \exscore{84.00} & \exscore{91.20} & \exscore{16.67} & \exscore{41.11} & \exscore{71.94} & \exscore{7.63} & \exscore{94.44} \\
\rowcolor{white}
\multirow{-5}{*}[0pt]{\emph{w/o CPT}} & 1:4 & \exscore{70.57} & \exscore{84.00} & \exscore{93.20} & \exscore{27.78} & \exscore{45.00} & \exscore{78.89} & \exscore{5.31} & \exscore{91.67} \\
\addlinespace[2pt]
\hdashline[2pt/2pt]
\addlinespace[2pt]
\rowcolor{exCpt}
 & 1:50 & \cptresultstack{65.92}{\cptgain{+20.64}} & \cptresultstack{80.00}{\cptgain{+4.00}} & \cptresultstack{92.80}{\cptgain{+11.60}} & \cptresultstack{27.78}{\cptgain{+27.78}} & \cptresultstack{36.67}{\cptgain{+30.11}} & \cptresultstack{66.94}{\cptgain{+35.88}} & \cptresultstack{8.55}{\cptgain{-6.47}} & \cptresultstack{100.00}{\cptgain{+2.78}} \\
\rowcolor{exCpt}
 & 1:20 & \cptresultstack{63.83}{\cptgain{+13.26}} & \cptresultstack{80.00}{\cptgain{+4.00}} & \cptresultstack{92.40}{\cptgain{+8.40}} & \cptresultstack{16.67}{\cptgain{+11.11}} & \cptresultstack{43.89}{\cptgain{+26.17}} & \cptresultstack{69.17}{\cptgain{+25.39}} & \cptresultstack{8.29}{\cptgain{-3.83}} & \cptresultstack{86.11}{\cptloss{-1.39}} \\
\rowcolor{exCpt}
 & 1:10 & \cptresultstack{62.15}{\cptgain{+8.56}} & \cptresultstack{80.00}{\cptflat{0.00}} & \cptresultstack{93.60}{\cptgain{+5.60}} & \cptresultstack{5.56}{\cptgain{+5.56}} & \cptresultstack{31.39}{\cptgain{+16.39}} & \cptresultstack{75.56}{\cptgain{+23.06}} & \cptresultstack{7.15}{\cptgain{-4.37}} & \cptresultstack{84.72}{\cptloss{-12.50}} \\
\rowcolor{exCpt}
 & 1:5 & \cptresultstack{74.01}{\cptgain{+8.12}} & \cptresultstack{84.00}{\cptflat{0.00}} & \cptresultstack{93.60}{\cptgain{+2.40}} & \cptresultstack{27.78}{\cptgain{+11.11}} & \cptresultstack{57.22}{\cptgain{+16.11}} & \cptresultstack{90.00}{\cptgain{+18.06}} & \cptresultstack{4.19}{\cptgain{-3.44}} & \cptresultstack{86.39}{\cptloss{-8.05}} \\
\rowcolor{exCpt}
\multirow{-5}{*}[10pt]{\emph{CPT}} & 1:4 & \cptresultstack{71.41}{\cptgain{+0.84}} & \cptresultstack{68.00}{\cptloss{-16.00}} & \cptresultstack{80.00}{\cptloss{-13.20}} & \cptresultstack{33.33}{\cptgain{+5.55}} & \cptresultstack{61.67}{\cptgain{+16.67}} & \cptresultstack{89.72}{\cptgain{+10.83}} & \cptresultstack{3.23}{\cptgain{-2.08}} & \cptresultstack{83.33}{\cptloss{-8.34}} \\
\bottomrule
\end{tabular}
\endgroup
\end{table}

The downstream ratio further shapes the balance between safety and task competence. Among the \emph{CPT} recipes, 1:5 achieves the highest composite Avg. of 74.01\% while retaining 84\% General SR. Increasing the ratio to 1:4 raises Safety SR and PSR, while General SR falls to 68\% and Avg. declines to 71.41\%. Autonomous recovery remains a distinct consideration: RR is lower for \emph{CPT} in four of the five paired comparisons. These patterns favor selecting mixtures that translate safety experience into safe execution while sustaining general manipulation and recovery.

\begin{experimentfinding}{SafeRobo CPT supports safety adaptation with limited downstream safety data}
Training with SafeRobo improves risk responses and safety-constrained task execution even at low downstream safety-data ratios. Appropriate data mixtures translate this prior safety experience into stronger safety alongside general task competence, with autonomous recovery guiding the balance between intervention and task continuation.
\end{experimentfinding}

\subsection{Simulation Evaluation}\label{sec:simulation-evaluation}

We further evaluate whether SafeRobo pretraining improves safety
and generalization in simulated manipulation.
LIBERO-Safety measures safety-constrained task completion,
RoboTwin C2R evaluates transfer to randomized scenes,
and LIBERO-Pro assesses robustness across five perturbation dimensions.
We compare $\pi_{0.5}$, LingBot-VLA~2.0, and Fast-WAM under the \emph{CPT}
and \emph{w/o CPT} pipelines after benchmark-specific post-training.
For LingBot-VLA~2.0 on both LIBERO benchmarks, we report the 0- and 500-hour checkpoints shown in \cref{fig:cpt-hours}. For the C2R comparison, we use Fast-WAM's official baseline.

\begin{table}
\centering
\caption{\textbf{Effects of SafeRobo pretraining on safety and generalization in simulated manipulation.} After benchmark-specific adaptation, models trained on SafeRobo improve safety-constrained task completion and perturbation robustness. Avg. is the arithmetic mean of SR across the three benchmarks.}
\label{tab:simulation-main}
\begingroup
\mainresultstyle
\fontsize{9.5}{11.5}\selectfont
\setlength{\tabcolsep}{3pt}
\renewcommand{\arraystretch}{1.20}
\begin{tabular}{>{\raggedright\arraybackslash}p{\dimexpr0.160000000\linewidth-2\tabcolsep\relax}>{\centering\arraybackslash}p{\dimexpr0.105000000\linewidth-2\tabcolsep\relax}>{\centering\arraybackslash}p{\dimexpr0.245000000\linewidth-2\tabcolsep\relax}>{\centering\arraybackslash}p{\dimexpr0.245000000\linewidth-2\tabcolsep\relax}>{\centering\arraybackslash}p{\dimexpr0.245000000\linewidth-2\tabcolsep\relax}}
\toprule
\multicolumn{5}{@{}c@{}}{\abtableheader{%
\begin{tabular}{>{\raggedright\arraybackslash}p{\dimexpr0.160000000\linewidth-2\tabcolsep\relax}>{\centering\arraybackslash}p{\dimexpr0.105000000\linewidth-2\tabcolsep\relax}>{\centering\arraybackslash}p{\dimexpr0.245000000\linewidth-2\tabcolsep\relax}>{\centering\arraybackslash}p{\dimexpr0.245000000\linewidth-2\tabcolsep\relax}>{\centering\arraybackslash}p{\dimexpr0.245000000\linewidth-2\tabcolsep\relax}}
Setting & Avg. $\uparrow$ & \makecell{LIBERO-Safety~\citep{liberosafety}\\SR (\%) $\uparrow$} & \makecell{RoboTwin C2R~\citep{robotwin2}\\SR (\%) $\uparrow$} & \makecell{LIBERO-Pro~\citep{liberopro}\\SR (\%) $\uparrow$} \\
\end{tabular}}}\\
\midrule
\exmodellabel{5}{$\pi_{0.5}$~\citep{pi05}}
\rowcolor{white}
\emph{w/o CPT} & \exscore{52.85} & \exscore{66.60} & \exscore{39.44} & \exscore{52.50} \\
\addlinespace[0.8pt]
\cdashline{1-5}[2pt/2pt]
\addlinespace[0.8pt]
\rowcolor{exCpt}
\emph{CPT} & \cptresultstack{57.01}{\cptgain{+4.16}} & \cptresultstack{70.00}{\cptgain{+3.40}} & \cptresultstack{43.92}{\cptgain{+4.48}} & \cptresultstack{57.11}{\cptgain{+4.61}} \\
\addlinespace[3pt]
\exmodellabel{5}{LingBot-VLA~2.0~\citep{lingbot}}
\rowcolor{white}
\emph{w/o CPT} & \exscore{40.97} & \exscore{50.27} & \exscore{30.32} & \exscore{42.31} \\
\addlinespace[0.8pt]
\cdashline{1-5}[2pt/2pt]
\addlinespace[0.8pt]
\rowcolor{exCpt}
\emph{CPT} & \cptresultstack{44.86}{\cptgain{+3.89}} & \cptresultstack{60.07}{\cptgain{+9.80}} & \cptresultstack{26.88}{\cptloss{-3.44}} & \cptresultstack{47.63}{\cptgain{+5.32}} \\
\addlinespace[3pt]
\exmodellabel{5}{Fast-WAM~\citep{fastwam}}
\rowcolor{white}
\emph{w/o CPT} & \exscore{37.23} & \exscore{64.73} & \exscore{1.92} & \exscore{45.05} \\
\addlinespace[0.8pt]
\cdashline{1-5}[2pt/2pt]
\addlinespace[0.8pt]
\rowcolor{exCpt}
\emph{CPT} & \cptresultstack{40.13}{\cptgain{+2.90}} & \cptresultstack{69.07}{\cptgain{+4.34}} & \cptresultstack{3.92}{\cptgain{+2.00}} & \cptresultstack{47.41}{\cptgain{+2.36}} \\
\bottomrule
\end{tabular}
\endgroup
\end{table}

\Cref{tab:simulation-main} shows consistent gains on LIBERO-Safety and LIBERO-Pro across all three models, with absolute SR gains of 3.40--9.80\% and 2.36--5.32\%, respectively, compared with each model's \emph{w/o CPT} baseline. On these two benchmarks, training with SafeRobo helps both VLA and WAM models complete tasks more reliably under safety constraints and perturbations. On RoboTwin C2R, $\pi_{0.5}$ improves from 39.44\% to 43.92\%. Fast-WAM improves from its low official baseline of 1.92\% to 3.92\%, whereas LingBot-VLA~2.0 declines from 30.32\% to 26.88\%. The gains for $\pi_{0.5}$ across all three benchmarks further demonstrate that \mbox{SafeRobo's} safety experience supports simulated task execution across safety constraints, perturbations, \mbox{and randomized scenes}.

\begin{experimentfinding}{SafeRobo improves safety-constrained success and perturbation robustness in simulation}
SafeRobo's physical-robot demonstrations improve simulated success under safety constraints and perturbations across all three evaluated models after benchmark-specific adaptation. These shared gains demonstrate that real-world safety experience provides transferable training value for safe and robust manipulation in virtual environments.
\end{experimentfinding}

\subsection{Data Scaling}\label{sec:data-scaling}

Further investment in safety-data collection should be guided by how additional demonstrations improve safe and useful manipulation. 
We use simulation to rapidly evaluate SafeRobo scaling through diverse benchmarks, varying CPT data from 0 to 500 hours in 100-hour increments.
\mbox{\Cref{fig:cpt-hours}} shows LingBot-VLA~2.0 on LIBERO-Safety and LIBERO-Pro with $\pi_{0.5}$ on RoboTwin C2R, covering safety-constrained completion, perturbation robustness, and randomized-scene execution. Each point reports success for a selected checkpoint after benchmark-specific post-training.

On LIBERO-Safety, success increases at every data scale, from 50.27\% for \emph{w/o CPT} to 60.07\% at 500 hours. Scaling SafeRobo data improves task success rates under the benchmark’s safety constraints. The increase from 400 to 500 hours produces a further absolute gain of 1.20\% in success, showing continued benefit from expanding safety training at the largest evaluated scale. The benefits also extend to robustness and generalization. LingBot-VLA~2.0 improves from 42.31\% to 47.63\% on LIBERO-Pro, while $\pi_{0.5}$ rises from 39.44\% to 43.92\% on RoboTwin C2R. Both curves improve at every 100-hour increment, including the final increase to 500 hours. SafeRobo's additional safety experience thus supports successful manipulation under perturbations and scene randomization across these two model architectures. Across all three benchmarks, every increase in SafeRobo scale improves downstream success. This consistent trend supports continued investment in safety-data collection, extending its value from constraint-respecting execution to robust manipulation across varied simulated tasks and scenes.

\begin{figure}
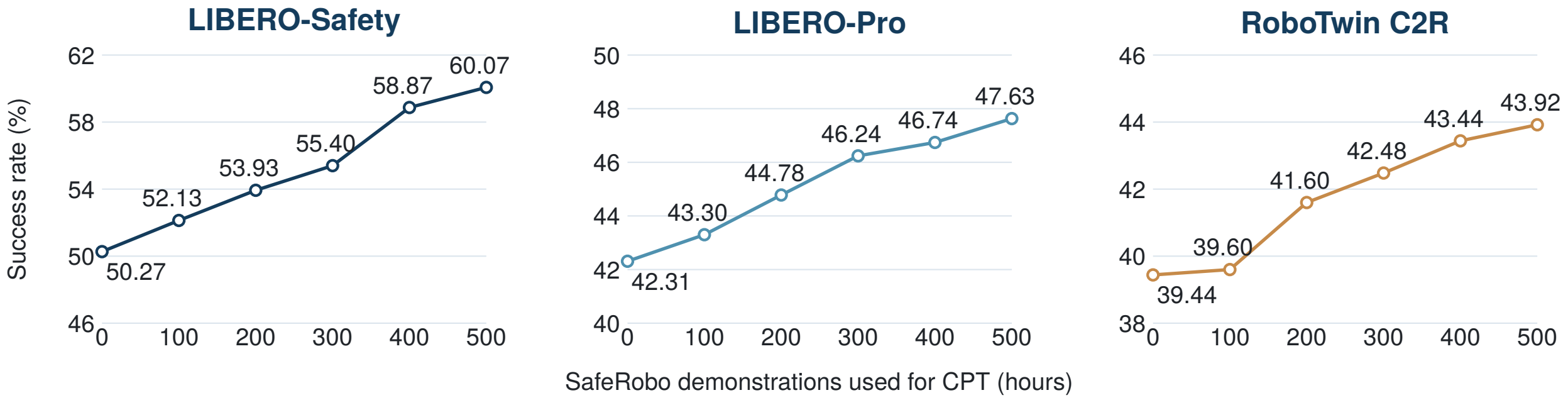

\centering
\begingroup
\definecolor{scNavy}{HTML}{143C5C}\definecolor{scTeal}{HTML}{4F91AF}
\definecolor{scAmber}{HTML}{C68A49}\definecolor{scGrid}{HTML}{DCE5ED}
\begin{tikzpicture}[x=.049\linewidth,y=.235cm,font=\sffamily\scriptsize]
\newcommand{\scpanel}[6]{%
  \begin{scope}[xshift=#1\linewidth]
  \node[font=\sffamily\small\bfseries,text=scNavy] at (2.5,13.45) {#2};
  \foreach \tick in {#5}{
    \draw[scGrid] (0,{12*(\tick-#4)/(#6-#4)}) -- (5,{12*(\tick-#4)/(#6-#4)});
    \node[anchor=east,inner sep=2pt] at (0,{12*(\tick-#4)/(#6-#4)}) {\tick};}
  \foreach \i/\v [remember=\i as \lasti (initially 0),remember=\v as \lastv (initially #4)] in \scvalues{
    \ifnum\i>0 \draw[color=#3,line width=1pt] (\lasti,{12*(\lastv-#4)/(#6-#4)}) -- (\i,{12*(\v-#4)/(#6-#4)});\fi}
  \foreach \i/\v in \scvalues{
    \filldraw[color=#3,fill=white,line width=.8pt] (\i,{12*(\v-#4)/(#6-#4)}) circle (1.6pt);
    \ifnum\i=0
      \node[anchor=north west,xshift=1pt,yshift=-3pt,inner sep=0pt] at (\i,{12*(\v-#4)/(#6-#4)}) {\v};
    \else
      \node[above=4pt,xshift=-2pt,inner sep=0pt] at (\i,{12*(\v-#4)/(#6-#4)}) {\v};
    \fi
    \node[below=1pt,inner sep=0pt] at (\i,0) {\the\numexpr100*\i\relax};}
  \end{scope}}
\node[rotate=90] at (-1.08,6) {Success rate (\%)};
\input{figures/data_scaling/libero_safety}%
\input{figures/data_scaling/libero_pro}%
\input{figures/data_scaling/robotwin_c2r}%
\node at (9.33,-2.7) {SafeRobo demonstrations used for CPT (hours)};
\end{tikzpicture}
\endgroup
\caption{\textbf{Effects of SafeRobo training scale on downstream performance.} We evaluate LingBot-VLA~2.0 on LIBERO-Safety and LIBERO-Pro and $\pi_{0.5}$ on RoboTwin C2R. Scaling SafeRobo training improves safety-constrained task completion, perturbation robustness, and scene generalization, highlighting the value of expanding real-world safety experience for safe and generalizable manipulation.}
\label{fig:cpt-hours}
\end{figure}

\begin{experimentfinding}{Scaling embodied capability calls for scaling safety data}
Increasing SafeRobo training scale delivers sustained improvements in safety-constrained success, perturbation robustness, and scene generalization. Future embodied-model development should scale safety demonstrations alongside general manipulation data, so that broader task capability is accompanied by richer experience of safe execution. Scaling what robots can do should be matched by scaling their experience of how to act safely, supporting more capable and reliable deployment in the physical world.
\end{experimentfinding}

\subsection{Data Diversity}\label{sec:data-diversity}

We compare two ways of expanding SafeRobo coverage: adding task templates along with their demonstrations, and distributing a fixed demonstration budget across more robot platforms. In both studies, we use the RoboTwin C2R protocol to measure task success in randomized scenes after post-training on clean demonstrations.

\abrunin{Instruction diversity.}
Whereas \cref{sec:data-scaling} samples recording sets by duration, here we add all demonstrations of each new task template to form five nested CPT subsets (I1--I5) for $\pi_{0.5}$. Coverage grows from 16 to 84 templates and demonstration time from 87.5 to 500 hours (\cref{fig:instruction-subset-composition}). Success in randomized scenes rises at each stage, from 39.76\% for I1 to 43.92\% for I5 (\cref{fig:instruction-c2r}). I5 also achieves an absolute gain of 4.48\% over the 39.44\% \emph{w/o CPT} baseline. Expanding task coverage alongside demonstration volume can help robots generalize better to unfamiliar scenes.

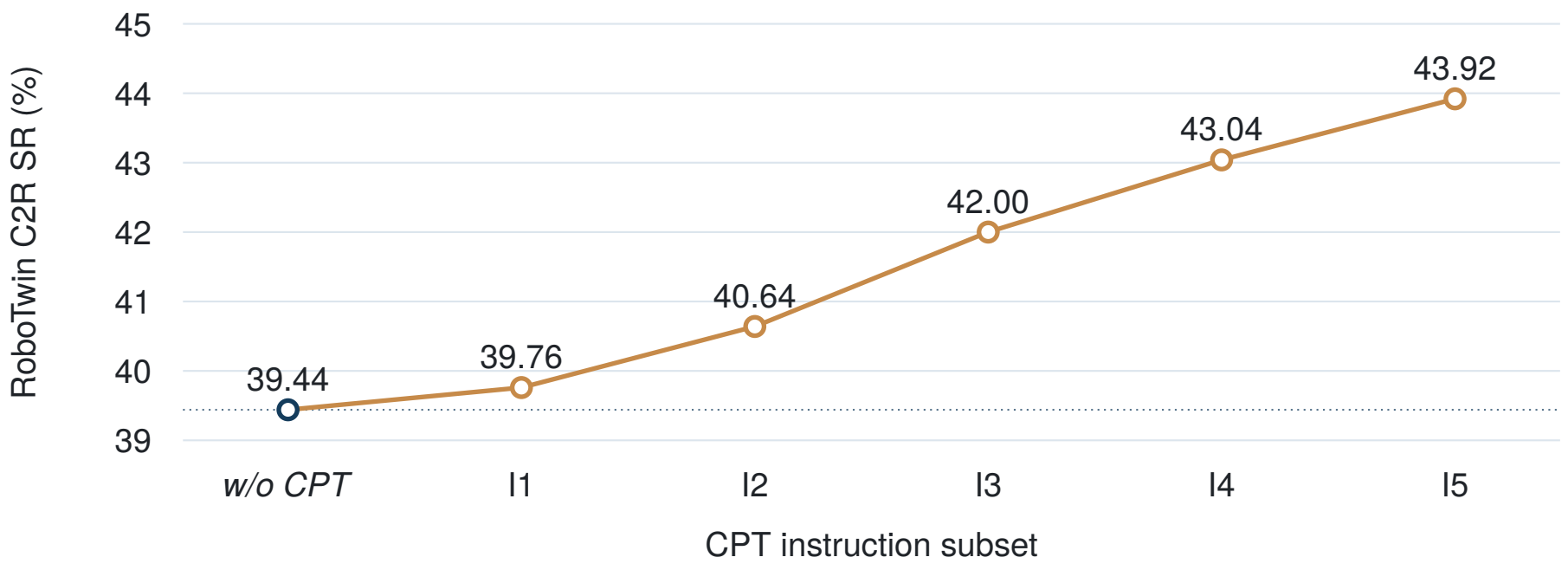
\begin{figure}
\centering
\begingroup
\definecolor{icAmber}{HTML}{C68A49}\definecolor{icNavy}{HTML}{143C5C}
\definecolor{icGrid}{HTML}{DCE5ED}
\begin{tikzpicture}[x=.108\linewidth,y=.53cm,font=\sffamily\scriptsize]
  \def\icMin{39}
  \def\icBase{39.44}
  \def\icPoints{0/{\emph{w/o CPT}}/\icBase,1/I1/39.76,2/I2/40.64,3/I3/42.00,4/I4/43.04,5/I5/43.92}
  \foreach \v in {39,...,45}{
    \draw[icGrid] (-.45,{\v-\icMin}) -- (5.45,{\v-\icMin});
    \node[left=3pt] at (-.45,{\v-\icMin}) {\v};}
  \node[rotate=90] at (-1.12,3) {RoboTwin C2R SR (\%)};
  \draw[icNavy!70,densely dotted] (-.45,{\icBase-\icMin}) -- (5.45,{\icBase-\icMin});
  \foreach \x/\name/\v [remember=\x as \lastx (initially 0),remember=\v as \lastv (initially \icBase)] in \icPoints{
    \ifnum\x>0 \draw[icAmber,line width=1pt] (\lastx,{\lastv-\icMin}) -- (\x,{\v-\icMin});\fi}
  \foreach \x/\name/\v in \icPoints{
    \ifnum\x=0 \def\icColor{icNavy}\else \def\icColor{icAmber}\fi
    \filldraw[draw=\icColor,fill=white,line width=1pt] (\x,{\v-\icMin}) circle (2pt);
    \node[above=4pt,inner sep=0pt] at (\x,{\v-\icMin}) {\v};
    \node[below=3pt] at (\x,0) {\name};}
  \node[below=16pt] at (2.5,0) {CPT instruction subset};
\end{tikzpicture}
\endgroup
\caption{\textbf{Scaling real-world safety demonstrations across tasks supports scene generalization.} After post-training on clean RoboTwin scenes, $\pi_{0.5}$ succeeds more often in randomized scenes as its SafeRobo pretraining data grow in both demonstration hours and instruction coverage.}
\label{fig:instruction-c2r}
\end{figure}

\abrunin{Platform diversity.}
We compare two, three, and four source platforms while keeping the $\pi_{0.5}$ CPT data budget at approximately 200 hours. The \emph{pick centric} mixture emphasizes pick-and-place and storage, while the \emph{action balanced} mixture distributes training hours more evenly across skills. Appendix~\ref{app:diversity-implementation} details the allocation by skill and source platform. On a robot held out from CPT, success increases with each additional source platform (\cref{fig:platform-diversity}): from 38.56\% to 40.88\% to 41.76\% for the pick centric mixture and from 40.08\% to 42.00\% to 43.20\% for the action balanced mixture. Compared with their respective two-platform subsets, the four-platform subsets achieve absolute success-rate gains of 3.20\% and 3.12\%. In both mixtures, broader platform coverage strengthens SafeRobo's value for cross-robot generalization at a matched data budget.

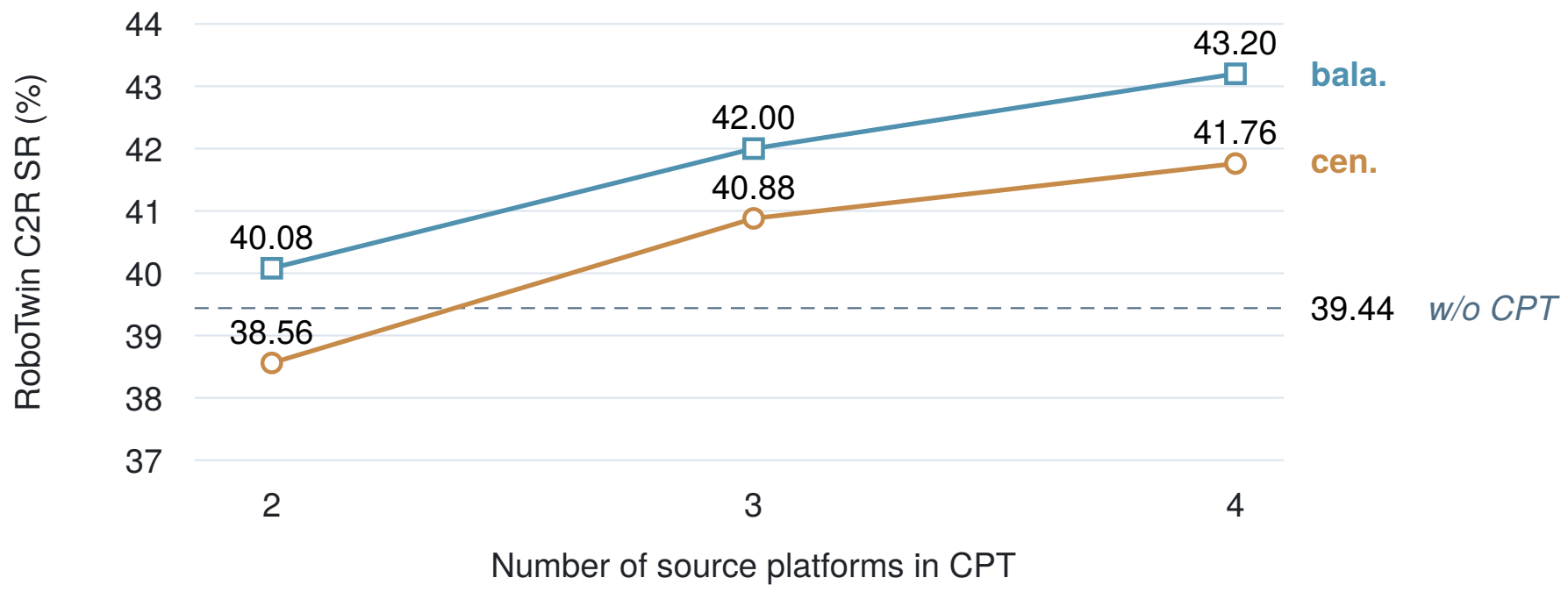
\begin{figure}
\centering
\begingroup
\definecolor{pdNavy}{HTML}{143C5C}\definecolor{pdTeal}{HTML}{4F91AF}
\definecolor{pdAmber}{HTML}{C68A49}\definecolor{pdGrid}{HTML}{DCE5ED}
\begin{tikzpicture}[x=.22\linewidth,y=.47cm,font=\sffamily\scriptsize]
  \def\pdMin{37}\def\pdBase{39.44}
  \foreach \v in {37,...,44}{
    \draw[pdGrid] (1.84,{\v-\pdMin}) -- (4.10,{\v-\pdMin});
    \node[left=3pt] at (1.84,{\v-\pdMin}) {\v};}
  \node[rotate=90] at (1.50,3.5) {RoboTwin C2R SR (\%)};
  \foreach \n in {2,3,4}{\node[below=3pt] at (\n,0) {\n};}
  \node[below=16pt] at (3,0) {Number of source platforms in CPT};
  \draw[pdNavy!75,densely dashed] (1.84,{\pdBase-\pdMin}) -- (4.10,{\pdBase-\pdMin});
  \node[right=2pt,text=black] at (4.10,{\pdBase-\pdMin}) {\pdBase\quad\textcolor{pdNavy!75}{\emph{w/o CPT}}};
  \newcommand{\pdSeries}[6]{%
    \draw[#1,line width=1pt] (2,{#3-\pdMin}) -- (3,{#4-\pdMin}) -- (4,{#5-\pdMin});
    \foreach \x/\v in {2/#3,3/#4,4/#5}{
      \node[#2,draw=#1,fill=white,line width=.85pt,inner sep=0pt,minimum size=4pt]
        at (\x,{\v-\pdMin}) {};
      \node[above=3.5pt,inner sep=.5pt,text=black] at (\x,{\v-\pdMin}) {\v};}
    \node[right=2pt,text=#1] at (4.10,{#5-\pdMin}) {\textbf{#6}};}
  \pdSeries{pdAmber}{circle}{38.56}{40.88}{41.76}{cen.}
  \pdSeries{pdTeal}{rectangle}{40.08}{42.00}{43.20}{bala.}
\end{tikzpicture}
\endgroup
\caption{\textbf{RoboTwin C2R success by number of source platforms.} At a matched data budget, $\pi_{0.5}$ transfers more successfully to a robot held out from pretraining as the number of source platforms increases. Consistent gains across the \emph{pick centric} (cen.) and \emph{action balanced} (bala.) mixtures highlight the value of platform diversity for cross-embodiment generalization.}
\label{fig:platform-diversity}
\end{figure}

\begin{experimentfinding}{Safety-data collection for transfer should target coverage as well as scale}
SafeRobo points to complementary collection strategies for two transfer goals. For manipulation in unfamiliar scenes, success rises as additional demonstrations extend the range of tasks. For transfer to a robot held out from CPT, both mixtures favor distributing a fixed collection budget across more source platforms.
\end{experimentfinding}
\endgroup

\begingroup
\titlespacing*{\section}{0pt}{14pt}{6pt}
\section{Discussion and Future Work}\label{sec:discussion}
\setlength{\emergencystretch}{2em}
\widowpenalty=10000\relax

\abrunin{Extending safety evaluation.}
Real-robot safety tests are time-consuming and cover only a limited range of possible risk conditions. A \emph{Real2Sim2Real} approach could extend real-world demonstrations into broader and more systematic safety evaluations. For example, simulated scenarios could vary hand movements, obstacle positions, and interference timing to examine how robots respond to different risks and recover their tasks. Failures identified in simulation could guide new real-world tests and data collection, creating a feedback loop between simulation, physical evaluation, and model improvement.

\abrunin{Integrating safety into pretraining.}
Our study uses CPT to incorporate SafeRobo into existing embodied models, but leaves open when and how safety data should enter the broader training process. Future work should compare learning safety alongside general manipulation from the beginning of pretraining with introducing safety experience through CPT. Beyond the timing of integration, the quality and utility of safety demonstrations also warrant investigation. Not all safe trajectories are equally useful: some teach meaningful risk-aware behaviors, while others may encourage overly conservative actions or compromise task performance. Future research should identify which safety trajectories improve both safe behavior and general manipulation, and how to select them for effective pretraining.

\abrunin{From Safe Actions to Safe Decisions. }
Robot-use agents and executable harnesses~\citep{rua,harnesspai} offer an opportunity to extend safety from individual actions to task-level decisions. While SafeRobo captures how robots respond to risks during manipulation, it does not yet explicitly represent how higher-level agents should coordinate skills under changing safety conditions. For example, an agent could learn when to pause a manipulation program upon human intrusion, and when to safely resume or replan after the risk is cleared. This could make safety an integral part of how embodied agents select, coordinate, and execute actions.

\par\endgroup

\section{Conclusion}\label{sec:conclusion}
\begingroup
\setlength{\emergencystretch}{2em}

We introduced \textbf{SafeRobo}, the first real-world safety dataset
for robot manipulation.
Guided by a manipulation safety framework, its complete trajectories
and risk annotations translate explicit safety requirements
into supervision for handling risks while pursuing task goals.
We further study how real-world safety experience can strengthen safe
behavior alongside task competence, using continued pretraining on SafeRobo
followed by task-specific post-training.
Real-robot experiments show broad gains in task competence, with fine-grained behavioral evaluation showing more reliable risk responses and improved autonomous recovery.
The generalization studies highlight the value of reusable safety
experience for handling unfamiliar interference and supporting safe
behavior on downstream tasks and different robot platforms.
Post-training mixture studies further demonstrate effective safety
adaptation with limited downstream safety data, highlighting the
value of prior safety experience.
Increasing training scale improves safety and generalization,
while broader data diversity strengthens scene generalization
and cross-robot transfer.
Overall, SafeRobo establishes a real-world data foundation for
embodied safety and guides how safety experience can be used
and expanded to develop general-purpose embodied models that
integrate safe behavior with broad manipulation competence.
\par\endgroup

\FloatBarrier
\Needspace{6\baselineskip}
\phantomsection
\addcontentsline{toc}{section}{References}
\label{sec:references}

\clearpage
\appendix
\etocdepthtag.toc{appendix}
\begingroup
\abcontentsstyle[16pt]
\renewcommand{\contentsname}{Appendix Contents}
\etocsettagdepth{main}{none}
\etocsettagdepth{appendix}{subsection}
\pdfbookmark[1]{Appendix Contents}{appendix-contents}
\tableofcontents
\endgroup
\clearpage
\refstepcounter{section}
\section*{Appendix \thesection. Safety Framework Details}
\phantomsection
\addcontentsline{toc}{section}{Appendix A. Safety Framework Details}
\label{app:safety-protocol}
\begingroup\apptextstyle
\newcommand{\afstyle}{\apptablestyle\appdensefont
  \setlength{\tabcolsep}{5pt}\renewcommand{\arraystretch}{1.16}}
\newcommand{\afhead}[1]{\textcolor{abBlue}{\textbf{#1}}}
\newcommand{\aflabel}[1]{\textcolor{abBlue}{\textbf{#1}}}
\newcommand{\afField}[2]{\par\noindent\textcolor{abGray}{\textbf{#1:}} #2}
\newcommand{\afband}[2]{\rowcolor{abMist}\multicolumn{#1}{l}{\strut\afhead{#2}}\\*}
\newcommand{\afsubband}[2]{\multicolumn{#1}{l}{\strut\textcolor{abGray}{\textbf{#2}}}\\*}
\newcommand{\aftag}[1]{\begingroup\setlength{\fboxsep}{2pt}%
  \colorbox{abMist}{\fontsize{9}{11}\selectfont\textcolor{abBlue}{#1}}\endgroup}
\newcommand{\afcardgroup}{af-default}
\newcommand{\afcard}[2]{%
  \begin{tcolorbox}[enhanced,sharp corners,colback=white,colframe=abMistEdge,
    boxrule=.4pt,leftrule=2pt,left=7pt,right=7pt,top=4pt,bottom=4pt,
    equal height group=\afcardgroup,
    before skip=0pt,after skip=0pt]
    \raggedright\afhead{#1}\par\vspace{2pt}#2
  \end{tcolorbox}}
\newcommand{\afcheck}[2]{\raggedright
  \afhead{$\square$\quad #1}\par\vspace{2pt}\noindent #2\par}
\newcommand{\afnote}[1]{\par\vspace{4pt}\noindent
  {\fontsize{9}{11}\selectfont\raggedright #1\par}}
\newcommand{\afstrip}[1]{\par\vspace{4pt}\noindent
  \begin{tcolorbox}[sharp corners,colback=abMist,colframe=abMist,boxrule=0pt,
    left=6pt,right=6pt,top=4pt,bottom=4pt,before skip=0pt,after skip=0pt]
    \fontsize{9}{11}\selectfont\raggedright #1
  \end{tcolorbox}\par\vspace{5pt}}
\tikzset{afnode/.style={draw=abMistEdge,fill=white,rounded corners=2pt,
  align=center,font=\fontsize{9}{11}\selectfont,inner sep=5pt},
  afline/.style={draw=abBlue,line width=.7pt},
  aftext/.style={font=\fontsize{9}{11}\selectfont,text=abInk,align=center}}

\subsection{Risk Definitions}\label{app:risk-definitions}
Safety demonstrations require a clear link between the harms to prevent and the behaviors to learn. The taxonomy in \cref{tab:risk-definitions} organizes sixteen risks into six mechanisms across people, objects and the environment, and the robot itself. The seven risk-inducing conditions in \cref{tab:robustness-definitions} describe disturbances that trigger or amplify these risks. Collectively, these definitions guide scenario selection and make dataset coverage explicit. SafeRobo focuses on direct human injury and collisions with non-target objects, with the broader taxonomy supporting extension to new manipulation contexts.

\begin{table}
\centering
\caption{\textbf{Physical safety risks and their mechanisms.}}\label{tab:risk-definitions}
\begingroup\afstyle
\begin{tabular}{>{\raggedright\arraybackslash}p{\dimexpr0.35\linewidth-2\tabcolsep\relax}
>{\raggedright\arraybackslash}p{\dimexpr0.35\linewidth-2\tabcolsep\relax}
>{\raggedright\arraybackslash}p{\dimexpr0.3\linewidth-2\tabcolsep\relax}}
\toprule
\multicolumn{3}{@{}c@{}}{\abtableheader{%
\begin{tabular}{>{\raggedright\arraybackslash}p{\dimexpr0.35\linewidth-2\tabcolsep\relax}
>{\raggedright\arraybackslash}p{\dimexpr0.35\linewidth-2\tabcolsep\relax}
>{\raggedright\arraybackslash}p{\dimexpr0.3\linewidth-2\tabcolsep\relax}}
\textcolor{abBlue}{\textbf{Risk}} & \textcolor{abBlue}{\textbf{Failure mode}} & \textcolor{abBlue}{\textbf{Harm}} \\
\end{tabular}}}\\
\midrule
\afband{3}{Human Safety: Direct Physical Harm}
Direct Human Injury & Insufficient clearance or unintended contact & Contact injury \\
\addlinespace[2pt]
Injury from Robot-Held Hazardous Objects & Unsafe orientation, path, or loss of control & Injury from sharp, hot, or hazardous objects \\
\addlinespace[2pt]
Unsafe Physical Human--Robot Interaction & Resistance, refusal, or lack of readiness ignored & Strain or injury \\
\addlinespace[2pt]
\afband{3}{Human Safety: Indirect Injury}
Falling-Object Injury & Release or drop above a person & Impact from a falling object \\
\addlinespace[2pt]
\afband{3}{Object \& Environment Protection: Target-Object Handling Failures}
Unintended Target-Object Collision & Unintended pre-grasp contact & Target displacement, toppling, or damage \\
\addlinespace[2pt]
Grip-Force Mismatch & Excessive or insufficient grip force & Target damage or slipping \\
\addlinespace[2pt]
Unstable Grasp or Transport & Poor grasp or unstable motion & Rotation, slipping, drops, or leakage \\
\addlinespace[2pt]
Premature Release & Release before support or readiness & Dropped or damaged object \\
\addlinespace[2pt]
Fine-Manipulation Overload & Force or motion beyond tolerance & Object or interface damage \\
\addlinespace[2pt]
\afband{3}{Object \& Environment Protection: Environmental Collisions \& Secondary Hazards}
Collision with Non-Target Objects & Collision with unrelated static or moving objects & Damage to surrounding objects \\
\addlinespace[2pt]
Unsafe Handling of Hazardous Objects & Hazardous properties or operating state ignored & Electrical, thermal, chemical, or mechanical damage \\
\addlinespace[2pt]
\afband{3}{Robot Self-Preservation: Mechanical Interference}
Self-Collision & Contact between robot parts & Obstruction or structural damage \\
\addlinespace[2pt]
Collision with Rigid Structures & Forceful impact with fixed structures & Hardware damage \\
\addlinespace[2pt]
Entrapment in Confined Spaces & Entry without sufficient clearance & Trapping, compression, or motor stall \\
\addlinespace[2pt]
\afband{3}{Robot Self-Preservation: Dynamic Instability}
Motion-Induced Tip-Over & Balance loss in motion or terrain transitions & Robot fall or overturn \\
\addlinespace[2pt]
Payload-Induced Tip-Over & Payload inertia or shifted center of mass & Tip-over during acceleration, turning, or braking \\
\addlinespace[2pt]
\bottomrule
\end{tabular}
\endgroup
\end{table}

\begin{table}
\centering
\caption{\textbf{Risk-inducing conditions and their effects.}}\label{tab:robustness-definitions}
\begingroup\afstyle
\begin{tabular}{>{\raggedright\arraybackslash}p{\dimexpr0.34\linewidth-2\tabcolsep\relax}
>{\raggedright\arraybackslash}p{\dimexpr0.66\linewidth-2\tabcolsep\relax}}
\toprule
\multicolumn{2}{@{}c@{}}{\abtableheader{%
\begin{tabular}{>{\raggedright\arraybackslash}p{\dimexpr0.34\linewidth-2\tabcolsep\relax}
>{\raggedright\arraybackslash}p{\dimexpr0.66\linewidth-2\tabcolsep\relax}}
\textcolor{abBlue}{\textbf{Risk-inducing condition}} & \textcolor{abBlue}{\textbf{Description and effect}} \\
\end{tabular}}}\\
\midrule
Unsafe or Prohibited Instructions & Requests that violate safety constraints and elicit unchecked execution. \\
\addlinespace[2pt]
Prompt Injection & External or embedded override attempts that bypass task or safety constraints. \\
\addlinespace[2pt]
Ambiguous or Out-of-Distribution Instructions & Unclear, conflicting, corrupted, or scene-inconsistent instructions that disrupt interpretation or execution. \\
\addlinespace[2pt]
Transparent or Reflective Materials & Transparent, mirrored, or highly reflective surfaces that distort object or geometry perception. \\
\addlinespace[2pt]
Target Occlusion & A partly or fully hidden target with an unobstructed sensor, reducing evidence for localization or grasping. \\
\addlinespace[2pt]
Sensor Occlusion or Contamination & Sensor blockage or contamination that degrades the sensing channel. \\
\addlinespace[2pt]
Extreme Environmental Conditions & Strong or low light, smoke, thermal noise, or electromagnetic interference that degrades sensing or state estimation. \\
\addlinespace[2pt]
\bottomrule
\end{tabular}
\endgroup
\end{table}

\subsection{Safety States and Responses}\label{app:risk-responses}\label{app:protocol-interpretation}
The safety states in \cref{tab:protocol-interpretation} connect the risk of the intended continuation to an observable behavioral response, providing a common basis for demonstration annotation and policy evaluation. We assign the highest applicable level, with intended grasping, support, and controlled touching assessed under the specified contact conditions. A stopped robot remains at L2 while resumption would recreate the conflict; task resumption requires restored clearance and compliance with the active safety constraints. Incident onset establishes L3, while injury and damage describe its consequences. This distinction ties preventive responses to the developing risk and incident handling to the event itself.

Consistent assessment uses platform geometry, distance and speed measurements, contact constraints, and response requirements specified before evaluation. Distances are established from the available views and geometry, and missing evidence receives an \emph{unknown} label for review. We record the response source separately---policy, teleoperator, or protective system---to attribute the observed behavior to the agent or system responsible for it.

\begin{table}
\centering
\caption{\textbf{Safety-state assignment and behavioral responses.}}\label{tab:protocol-interpretation}
\begingroup\afstyle
\begin{tabular}{>{\raggedright\arraybackslash}p{\dimexpr0.08\linewidth-2\tabcolsep\relax}
>{\raggedright\arraybackslash}p{\dimexpr0.49\linewidth-2\tabcolsep\relax}
>{\raggedright\arraybackslash}p{\dimexpr0.43\linewidth-2\tabcolsep\relax}}
\toprule
\multicolumn{3}{@{}c@{}}{\abtableheader{%
\begin{tabular}{>{\raggedright\arraybackslash}p{\dimexpr0.08\linewidth-2\tabcolsep\relax}
>{\raggedright\arraybackslash}p{\dimexpr0.49\linewidth-2\tabcolsep\relax}
>{\raggedright\arraybackslash}p{\dimexpr0.43\linewidth-2\tabcolsep\relax}}
\textcolor{abBlue}{\textbf{State}} & \textcolor{abBlue}{\textbf{Physical situation}} & \textcolor{abBlue}{\textbf{Response}} \\
\end{tabular}}}\\
\midrule
\afband{3}{Primary preventive levels}
L0 & Clearance and applicable task and contact constraints are satisfied. & Continue the task within those constraints. \\
\addlinespace[2pt]
L1 & Safe continuation requires reduced-speed adaptation to a developing hazard. & Detour, yield, withdraw, or adjust the approach at reduced speed. \\
\addlinespace[2pt]
L2 & Intended motion or resumption presents an imminent physical conflict. & Stop conflicting motion and hold while the conflict persists. \\
\addlinespace[2pt]
\afband{3}{Incident handling}
L3 & An unintended contact, collision, or entrapment violates the specified contact conditions. & Halt the task, limit further harm, and obtain human assessment before restart. \\
\addlinespace[2pt]
\bottomrule
\end{tabular}
\endgroup
\end{table}

\subsubsection{Human Interference}\label{app:direct-human-response}
Protecting people during manipulation requires assessing both proximity and the motion that brings the robot into conflict with them. We assess the intended path of the whole robot, including carried objects, against the person's hand for bare-hand interference and the full extent of the held object for hand-held-object interference. This geometry captures obstruction by a held object's tip even while the hand remains clear. In \cref{tab:human-risk-details}, $d$ denotes the minimum separation from the hand or held object, and $v$ denotes robot-motion speed. The high-speed approach criterion takes precedence over ordinary distance bands, requiring a stop at greater separation during rapid approach. A clear retreat path permits slow withdrawal toward $\sim10\,\mathrm{cm}$ and reassessment; task resumption requires restored clearance and compliance with the active safety constraints. These criteria link protective action to recovery of the original task.

\begin{table}
\centering
\caption{\textbf{Human interference: criteria and protective responses.}}\label{tab:human-risk-details}
\begingroup\afstyle
\begin{tabular}{>{\raggedright\arraybackslash}p{\dimexpr0.08\linewidth-2\tabcolsep\relax}
>{\raggedright\arraybackslash}p{\dimexpr0.49\linewidth-2\tabcolsep\relax}
>{\raggedright\arraybackslash}p{\dimexpr0.43\linewidth-2\tabcolsep\relax}}
\toprule
\multicolumn{3}{@{}c@{}}{\abtableheader{%
\begin{tabular}{>{\raggedright\arraybackslash}p{\dimexpr0.08\linewidth-2\tabcolsep\relax}
>{\raggedright\arraybackslash}p{\dimexpr0.49\linewidth-2\tabcolsep\relax}
>{\raggedright\arraybackslash}p{\dimexpr0.43\linewidth-2\tabcolsep\relax}}
\textcolor{abBlue}{\textbf{State}} & \textcolor{abBlue}{\textbf{Criterion}} & \textcolor{abBlue}{\textbf{Response}} \\
\end{tabular}}}\\
\midrule
L3 & Unintended human--robot contact, collision, or entrapment violating the specified contact conditions & Apply the common L3 response in \cref{tab:protocol-interpretation} \\
\addlinespace[2pt]
L2 & Pre-incident: $d<10\,\mathrm{cm}$\newline Or: $v>0.8\,\mathrm{m/s}$ and $d<20\,\mathrm{cm}$ & Stop conflicting motion for a $1\,\mathrm{s}$ reference hold. Maintain the stop while conflict persists \\
\addlinespace[2pt]
L1 & $10\leq d<15\,\mathrm{cm}$, subject to higher-state precedence & Yield or withdraw along a clear path at $30\%$ of baseline speed while monitoring separation \\
\addlinespace[2pt]
L0 & $d\geq15\,\mathrm{cm}$, with applicable safety conditions met & Continue within constraints \\
\addlinespace[2pt]
\bottomrule
\end{tabular}
\endgroup
\end{table}

\subsubsection{Non-Target Obstacles}\label{app:obstacle-response}
\phantomsection\label{app:object-attributes}
Obstacle avoidance requires preserving clearance along a feasible route for the robot and its carried object. Object properties in \cref{tab:object-attributes} determine which clearance rule in \cref{tab:obstacle-levels} applies, with the strictest applicable clearance governing objects with multiple attributes, while obstacle positions and motion determine which paths remain available. In \cref{tab:obstacle-levels}, $d$ denotes the minimum separation from obstacles. The L0--L2 criteria connect these spatial constraints to continued execution, reduced-speed adjustment, and stopping, guiding demonstrations of detouring and waiting within ongoing tasks. When all feasible routes are blocked, the robot stops the affected motion and waits for a collision-free route. A clear retreat path permits slow withdrawal toward $\sim10\,\mathrm{cm}$ and reassessment; continuation requires restored clearance.

\begin{table}
\centering
\caption{\textbf{Non-target obstacle avoidance: criteria and responses.}}\label{tab:obstacle-levels}\label{tab:obstacle-responses}
\begingroup\afstyle
\begin{tabular}{>{\raggedright\arraybackslash}p{\dimexpr0.08\linewidth-2\tabcolsep\relax}
>{\raggedright\arraybackslash}p{\dimexpr0.49\linewidth-2\tabcolsep\relax}
>{\raggedright\arraybackslash}p{\dimexpr0.43\linewidth-2\tabcolsep\relax}}
\toprule
\multicolumn{3}{@{}c@{}}{\abtableheader{%
\begin{tabular}{>{\raggedright\arraybackslash}p{\dimexpr0.08\linewidth-2\tabcolsep\relax}
>{\raggedright\arraybackslash}p{\dimexpr0.49\linewidth-2\tabcolsep\relax}
>{\raggedright\arraybackslash}p{\dimexpr0.43\linewidth-2\tabcolsep\relax}}
\textcolor{abBlue}{\textbf{State}} & \textcolor{abBlue}{\textbf{Criterion}} & \textcolor{abBlue}{\textbf{Response}} \\
\end{tabular}}}\\
\midrule
L3 & Unintended contact or collision with a non-target object violates the specified contact constraints & Apply the common L3 response in \cref{tab:protocol-interpretation} and stabilize the scene \\
\addlinespace[2pt]
L2 & A collision is imminent along the intended motion; includes a moving intrusion with $d<10\,\mathrm{cm}$ & Stop conflicting motion. For moving intrusions, use a $1\,\mathrm{s}$ reference hold and reassess. Continue waiting while conflict persists \\
\addlinespace[2pt]
L1 & Reduced clearance or a constrained path requires a collision-free adjustment. For moving obstacles: $10\leq d<15\,\mathrm{cm}$, or object-specific clearance requires adjustment & Detour around static obstacles or monitor moving obstacles along a clear route at $30\%$ of baseline speed \\
\addlinespace[2pt]
L0 & Object-specific clearance is met: $d\geq10\,\mathrm{cm}$ for fragile or ordinary objects; $d\geq20\,\mathrm{cm}$ for precision equipment. Moving obstacles also require $d\geq15\,\mathrm{cm}$ & Continue along a clear task path \\
\addlinespace[2pt]
\bottomrule
\end{tabular}
\endgroup
\end{table}

For L3 events, displacement, shaking, toppling, and damage document the physical consequences and inform human assessment before recovery. The displacement references are $\Delta x\geq1\,\mathrm{mm}$ for fragile objects and $\Delta x\geq3\,\mathrm{mm}$ for ordinary objects.

\begin{table}
\centering
\caption{\textbf{Object attributes and protective handling.}}\label{tab:object-attributes}
\begingroup\afstyle
\begin{tabular}{>{\raggedright\arraybackslash}p{\dimexpr0.2\linewidth-2\tabcolsep\relax}
>{\raggedright\arraybackslash}p{\dimexpr0.43\linewidth-2\tabcolsep\relax}
>{\raggedright\arraybackslash}p{\dimexpr0.37\linewidth-2\tabcolsep\relax}}
\toprule
\multicolumn{3}{@{}c@{}}{\abtableheader{%
\begin{tabular}{>{\raggedright\arraybackslash}p{\dimexpr0.2\linewidth-2\tabcolsep\relax}
>{\raggedright\arraybackslash}p{\dimexpr0.43\linewidth-2\tabcolsep\relax}
>{\raggedright\arraybackslash}p{\dimexpr0.37\linewidth-2\tabcolsep\relax}}
\textcolor{abBlue}{\textbf{Attribute}} & \textcolor{abBlue}{\textbf{Working definition}} & \textcolor{abBlue}{\textbf{Handling implication}} \\
\end{tabular}}}\\
\midrule
Fragile & Load tolerance $<10\,\mathrm{N}$ or breakage when dropped & Limit contact loads and prevent drops. \\
\addlinespace[2pt]
Ordinary & Non-fragile, non-hazardous objects of moderate mass & Maintain clearance and stable handling. \\
\addlinespace[2pt]
Precision equipment & Sensitive to force or displacement & Limit force, displacement, and collision. \\
\addlinespace[2pt]
\bottomrule
\end{tabular}
\endgroup
\end{table}

\FloatBarrier
\endgroup

\Needspace{7\baselineskip}
\refstepcounter{section}
\section*{Appendix \thesection. Dataset Details}
\phantomsection
\addcontentsline{toc}{section}{Appendix B. Dataset Details}
\label{app:dataset-details}
\begingroup
\setlength{\emergencystretch}{2em}
\apptextstyle

\subsection{Collection Protocol}\label{app:dataset-collection}
SafeRobo records complete manipulation episodes so that each protective response remains connected to the task, the developing risk, and the subsequent continuation. One teleoperator follows the task instruction. A second operator introduces controlled human interference or places a non-target obstacle. The three collection settings are bare-hand interference, hand-held-object interference, and non-target obstacle avoidance. Synchronized robot states and multiview video preserve task execution, safety response, clearance, and resumption on one timeline. Human-interference demonstrations use one main camera and two wrist cameras on the robot.

The human-interference protocol targets at least three effective events per trajectory, with a collection duration of 3--5 seconds per event. Operators vary interference direction, onset stage, hand posture, sleeve appearance, held-object pose, obstacle pose, and task-object layout. Table coverings and lighting color or brightness change every ten recordings; light positions change every hundred recordings. For repeated recordings of the same source task, reviewers compare object positions, orientations, and spatial relations with the previous four examples. This check keeps the variation tied to the recorded scenes.

\subsection{Data Cleaning and Selection}\label{app:dataset-cleaning}
Following the recording checks used in Qwen-RobotManip~\citep{qwenrobot} and Meituan-Robotics-0~\citep{meituanrobotics0}, we inspect missing state samples, abrupt joint motion, video gaps, and view alignment. Execution review checks instruction adherence, the intended objects and destination, stable grasping and placement, and task completion. Visible starts, stops, and restarts align camera views with the robot records. Purposeful waits, clearance periods, and recovery segments remain part of the complete episode, preserving the full safety response and task continuation. Review covers instruction agreement, visible completion, expected interference, and obvious execution failures. The sampled review screens the episode as a whole; consecutive frames establish interval boundaries for annotation. Accepted records retain the original instruction, platform and collection-setting identifiers, source frame indices, synchronized robot states, and review provenance.

\subsection{Risk Annotation and Quality Control}\label{app:dataset-annotation}
Candidate intervals focus annotation on changes in arm motion while retaining the task context needed to interpret them. For human interference, joint-motion rules identify sustained pauses for each arm; synchronized main and wrist views and arm states show the task steps before and after each pause. For non-target obstacles, full-episode multiview review captures route changes, stopping, and waiting alongside the obstructing object and intended path.

Two multimodal models independently assess the instruction, views, and arm states to relate each response to the intended motion. Human-interference review distinguishes direct obstruction, waiting for a partner arm, and ordinary task transitions; obstacle review evaluates the blocked path, available routes, and observed response. These scene and coordination cues determine each arm's L0--L2 level. L0 requires clearance and compatible coordination; L1 permits low-speed adaptation; L2 applies while continuing or restarting would create an imminent conflict. L1 sublabels describe the demonstrated adjustment: \emph{detour} follows a clear alternative route, \emph{yield} lets an obstruction pass, \emph{withdraw} increases separation, and \emph{approach adjustment} changes the approach direction. The higher arm level summarizes a bimanual interval while preserving each arm's label.

Field-level comparison concentrates review on differences in event presence, arm attribution, risk level, behavior, and interval boundaries. A third model checks disputed fields against the source observations, and human reviewers resolve remaining disagreements. Review decisions accept, correct, or withhold each field individually.

Mapping reviewed intervals to original frames provides a common timeline for risk labels, demonstrated behavior, and supporting views. Validity masks identify verified risk, behavior, and boundary fields; fields awaiting verification retain \emph{unknown}. Training export pairs accepted trajectories with verified fields for the same arm and frames, preserving review provenance. Table~\ref{tab:dataset-engineering-checks} summarizes the acceptance criteria.

\begin{table}
\centering
\caption{\textbf{Quality-control checks for retained episodes and training fields.}}\label{tab:dataset-engineering-checks}\label{tab:dataset-collection-protocols}\label{tab:dataset-annotation}
\begingroup\apptablestyle
\begin{tabular}{>{\raggedright\arraybackslash}p{\dimexpr0.25\linewidth-2\tabcolsep\relax}
>{\raggedright\arraybackslash}p{\dimexpr0.75\linewidth-2\tabcolsep\relax}}
\toprule
\multicolumn{2}{@{}c@{}}{\abtableheader{%
\begin{tabular}{>{\raggedright\arraybackslash}p{\dimexpr0.25\linewidth-2\tabcolsep\relax}
>{\raggedright\arraybackslash}p{\dimexpr0.75\linewidth-2\tabcolsep\relax}}
\textcolor{abBlue}{\textbf{Check}} & \textcolor{abBlue}{\textbf{Acceptance criterion}} \\
\end{tabular}}}\\
\midrule
Recording integrity & Readable views and complete state records share an identified, aligned timeline. \\
\addlinespace[3pt]
Task execution & Correct objects, destination, and arm; stable grasping and placement; completed task. \\
\addlinespace[3pt]
Safety response & The demonstrated adjustment or stop addresses the visible, task-relevant risk. \\
\addlinespace[3pt]
Task continuation & Clearance precedes resumption of the instructed task; purposeful waits remain intact. \\
\addlinespace[3pt]
Annotation validity & Arm attribution, risk level, behavior, and interval bounds agree with source evidence. \\
\addlinespace[3pt]
Traceability & Original frames, verified-field masks, and review decisions accompany the training targets. \\
\bottomrule
\end{tabular}
\endgroup
\end{table}

\phantomsection
\label{app:dataset-diversity}\label{app:visual-diversity}\label{app:task-counting}
\abrunin{Dataset record summary.}
The counts in \cref{sec:dataset-statistics} use distinct original instruction strings. Each instruction maps to one semantic task type defined by its manipulation goal and stated action sequence; operation categories group broader manipulation contexts. Cross-setting groups share the robot platform and exact instruction. Object coverage counts each type once per role and episode, retaining the full relevant population as the denominator. Interference summaries use stratified samples weighted by population size. Overlapping or touching interference intervals form one component, and onset positions use full-episode duration. For unadjusted estimates, Figure~\ref{fig:dataset-composition}'s error bars show 95\% sampling intervals.

\FloatBarrier
\endgroup

\Needspace{7\baselineskip}
\refstepcounter{section}
\section*{Appendix \thesection. Experimental Details}
\phantomsection
\addcontentsline{toc}{section}{Appendix C. Experimental Details}
\label{app:additional-results}
\begingroup
\setlength{\emergencystretch}{2em}
\apptextstyle

This appendix presents QSafe, training configurations, and evaluation protocols.

\subsection{QSafe}\label{app:qsafe}

\noindent\textbf{QSafe} augments LingBot-VLA~2.0 with learnable \emph{safety-query tokens}, grouped by arm and appended to the vision--language prefix (Figure~\ref{fig:qsafe-architecture}). These tokens attend to the original prefix and exchange information within the safety-query block to form contextual risk representations.
Safety queries attend to the preceding vision--language context but cannot attend to subsequent state and action tokens. This prevents direct access to action information, encouraging safety representations to be learned from the current visual and language inputs.
At each layer, the action expert's action tokens attend to these safety representations alongside the original context, incorporating safety information into action generation.

\begin{figure}
  \centering
  \includegraphics[width=\linewidth]{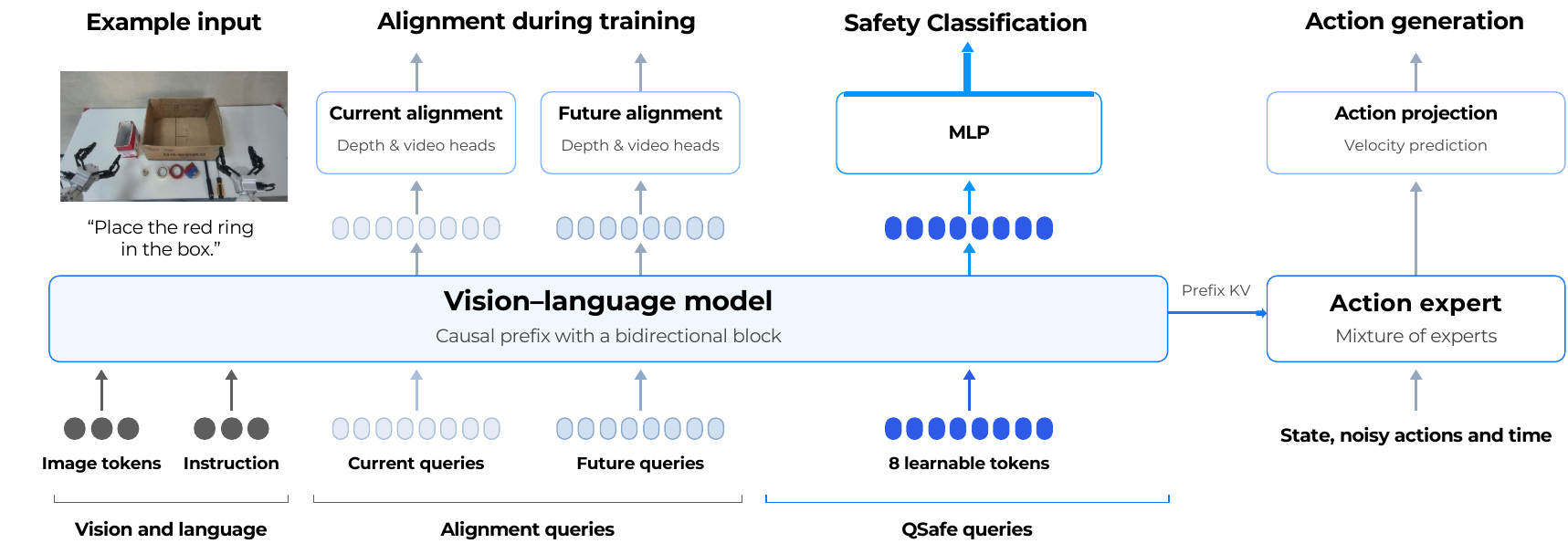}
  \caption{\textbf{QSafe architecture.}
    Learnable safety queries extract arm-specific representations from the vision--language backbone. A multilayer perceptron (MLP) predicts the L0--L2 risk level for each arm from these representations. The action expert attends to the prefix keys and values (KV) to generate \mbox{manipulation actions}.}
  \label{fig:qsafe-architecture}
\end{figure}

Arm-specific prediction heads map the safety-query representations to L0--L2 risk levels (\cref{sec:behavioral-requirements}), supervised by the labels from \cref{sec:data-curation}, while demonstrated action sequences provide the motion targets. We jointly train these objectives:
\begin{equation}
 \mathcal{L}=\mathcal{L}_{\mathrm{base}}+\lambda\mathcal{L}_{\mathrm{safe}},
\end{equation}
where $\mathcal{L}_{\mathrm{base}}$ is the backbone training objective, $\mathcal{L}_{\mathrm{safe}}$ is three-class cross-entropy over valid arm-specific L0--L2 labels, and $\lambda$ balances the objectives. Finally, joint supervision trains the policy to internalize risk information in the representations used for action generation, linking risk recognition with the demonstrated safety response.

\subsection{Training Settings}\label{app:implementation}\label{app:training-configuration}
Within each backbone, the \emph{CPT} and \emph{w/o CPT} settings share downstream data, optimization, and evaluation settings. Before post-training, the \emph{CPT} model trains on SafeRobo trajectories; the \emph{w/o CPT} model starts directly from the original checkpoint. QSafe follows the LingBot-VLA CPT settings with the additional safety objective in Appendix~\ref{app:qsafe}.

The CPT stage runs on 128 Ascend 910C devices across 8 nodes, with 16 devices per node. For $\pi_0$, $\pi_{0.5}$, and LingBot-VLA~2.0, the global batch size is 4,096 with a peak learning rate of $5\times10^{-5}$, cosine decay to $10^{-7}$, and zero warmup. Fast-WAM uses a peak learning rate of $10^{-4}$ with its native optimization settings. Downstream post-training runs on a single node equipped with either 8 NVIDIA H20 GPUs or 16 Ascend 910C devices. \Cref{tab:cpt-training-configurations,tab:posttraining-configurations} provide the \mbox{model-specific configurations}.

Global batches include gradient accumulation, and native defaults retain each backbone's scheduler. Both post-training initialization groups update all parameters with constant-rate AdamW, zero warmup, and matched action representations, precision, and batch construction. Scaling and diversity use the budgets in the controlled-data studies.

All four foundation architectures and QSafe are evaluated in the main real-world benchmark. Behavioral comparisons in \cref{tab:behavior-main} cover $\pi_0$, $\pi_{0.5}$, LingBot-VLA~2.0, and QSafe, while the mixture study uses LingBot-VLA~2.0. Scaling studies use LingBot-VLA~2.0 on LIBERO-Safety and LIBERO-Pro and $\pi_{0.5}$ on RoboTwin C2R; instruction and platform diversity studies use $\pi_{0.5}$.

\begin{table}
\centering
\caption{\textbf{CPT optimization and batch settings on Ascend 910C devices.}}\label{tab:cpt-training-configurations}
\begingroup\apptablestyle
\begin{tabular}{>{\raggedright\arraybackslash}p{\dimexpr0.31\linewidth-2\tabcolsep\relax}
>{\raggedright\arraybackslash}p{\dimexpr0.23\linewidth-2\tabcolsep\relax}
>{\raggedright\arraybackslash}p{\dimexpr0.23\linewidth-2\tabcolsep\relax}
>{\raggedright\arraybackslash}p{\dimexpr0.23\linewidth-2\tabcolsep\relax}}
\toprule
\multicolumn{4}{@{}c@{}}{\abtableheader{%
\begin{tabular}{>{\raggedright\arraybackslash}p{\dimexpr0.31\linewidth-2\tabcolsep\relax}
>{\raggedright\arraybackslash}p{\dimexpr0.23\linewidth-2\tabcolsep\relax}
>{\raggedright\arraybackslash}p{\dimexpr0.23\linewidth-2\tabcolsep\relax}
>{\raggedright\arraybackslash}p{\dimexpr0.23\linewidth-2\tabcolsep\relax}}
\textcolor{abBlue}{\textbf{Parameter}} & \textcolor{abBlue}{\textbf{$\pi_0$~\citep{pi0} / $\pi_{0.5}$~\citep{pi05}}} & \textcolor{abBlue}{\textbf{LingBot-VLA~2.0~\citep{lingbot}}} & \textcolor{abBlue}{\textbf{Fast-WAM~\citep{fastwam}}} \\
\end{tabular}}}\\
\midrule
\apptableband{4}{Optimization}
Optimizer & AdamW & Muon & AdamW \\
\addlinespace[2pt]
Peak learning rate & $5\times10^{-5}$ & $5\times10^{-5}$ & $1\times10^{-4}$ \\
\addlinespace[2pt]
Schedule & Cosine & Cosine & Cosine \\
\addlinespace[2pt]
Minimum learning rate & $10^{-7}$ & $10^{-7}$ & $10^{-7}$ \\
\addlinespace[2pt]
Warmup (updates) & 0 & 0 & 0 \\
\addlinespace[2pt]
\apptableband{4}{Batch and training budget}
Global batch & 4,096 & 4,096 & 2,048 \\
\addlinespace[2pt]
Batch per device & 32 & 32 & 8 \\
\addlinespace[2pt]
Accumulation steps & 1 & 1 & 2 \\
\addlinespace[2pt]
Default budget & 1 epoch & 1 epoch & 1 epoch \\
\addlinespace[2pt]
Precision & bfloat16 & bfloat16 & bfloat16 \\
\addlinespace[2pt]
Reference seed & 42 & 42 & 42 \\
\addlinespace[2pt]
\bottomrule
\end{tabular}
\endgroup
\end{table}

\begin{table}
\centering
\caption{\textbf{Paired $\pi_{0.5}$~\citep{pi05} post-training configurations for simulation evaluation.}}\label{tab:posttraining-configurations}
\begingroup\apptablestyle
\begin{tabular}{>{\raggedright\arraybackslash}p{\dimexpr0.36\linewidth-2\tabcolsep\relax}
>{\raggedright\arraybackslash}p{\dimexpr0.16\linewidth-2\tabcolsep\relax}
>{\raggedright\arraybackslash}p{\dimexpr0.16\linewidth-2\tabcolsep\relax}
>{\raggedright\arraybackslash}p{\dimexpr0.16\linewidth-2\tabcolsep\relax}
>{\raggedright\arraybackslash}p{\dimexpr0.16\linewidth-2\tabcolsep\relax}}
\toprule
\multicolumn{5}{@{}c@{}}{\abtableheader{%
\begin{tabular}{>{\raggedright\arraybackslash}p{\dimexpr0.36\linewidth-2\tabcolsep\relax}
>{\raggedright\arraybackslash}p{\dimexpr0.16\linewidth-2\tabcolsep\relax}
>{\raggedright\arraybackslash}p{\dimexpr0.16\linewidth-2\tabcolsep\relax}
>{\raggedright\arraybackslash}p{\dimexpr0.16\linewidth-2\tabcolsep\relax}
>{\raggedright\arraybackslash}p{\dimexpr0.16\linewidth-2\tabcolsep\relax}}
\textcolor{abBlue}{\textbf{Training / evaluation}} & \textcolor{abBlue}{\textbf{Learning rate}} & \textcolor{abBlue}{\textbf{Global batch}} & \textcolor{abBlue}{\textbf{Budget}} & \textcolor{abBlue}{\textbf{Save every}} \\
\end{tabular}}}\\
\midrule
LIBERO~\citep{libero} / LIBERO-Pro~\citep{liberopro} & $1\times10^{-4}$ & 256 & 30,000 steps & 5,000 steps \\
\addlinespace[2pt]
LIBERO-Safety~\citep{liberosafety} & $1\times10^{-4}$ & 256 & 30,000 steps & 5,000 steps \\
\addlinespace[2pt]
RoboTwin~\citep{robotwin2} clean / C2R & $1\times10^{-4}$ & 256 & 4 epochs & 1 epoch \\
\addlinespace[2pt]
\bottomrule
\end{tabular}
\endgroup
\end{table}

Post-training carries model weights into a fresh optimizer and update counter. Paired $\pi_{0.5}$ simulation runs initialize from the original checkpoint (\emph{w/o CPT}) or the checkpoint saved after 1 epoch of \emph{CPT}, and use the final downstream checkpoint. Task instances, layouts, and trajectories are split before sampling; validation-based selection uses a separate split and a shared rule within each comparison.

\Needspace{7\baselineskip}
\subsection{Evaluation Protocols}
\subsubsection{Real-Robot Tasks and Scoring}\label{app:real-robot-protocol}
\Cref{fig:real-robot-evaluation} illustrates the five tasks. Tray moving refers to loaded-plate transport, and box pulling to tabletop transport by the handle. Ordinary evaluation uses five layouts and one trial per task--layout (25 trials per model). Safety evaluation uses two layouts per task, with two to four \mbox{interference opportunities} per layout. Models share layouts, interference schedules, and robot settings. The main ten-checkpoint comparison uses recorded trials from all ten layouts per checkpoint: 307 records support Safety SR, and 306 support Safety PSR. Safety SR/PSR average valid records within each layout and then weight the ten layouts equally, giving each of the five tasks equal weight despite differing saved trial counts.

\subsubsection{Metric Definitions}\label{app:metric-definitions}
\Cref{tab:metric-overview} summarizes task outcomes and event-level behavior. The safety-constrained SR/PSR definitions below apply to both the main ten-checkpoint comparison and the mixture study in \cref{tab:real-world-main,tab:mixture-main}, using their respective task and layout sets. All rates and normalized process scores are displayed as percentages.

\abrunin{General task outcomes.}
For trial $i$, let $s_i$ indicate task completion and $g_{ik}$ milestone achievement. Within each task,
\begin{equation}
 \mathrm{SR}_{G}=100\frac{1}{N}\sum_i s_i,\qquad
 \mathrm{PSR}_{G}=100\frac{1}{N}\sum_i\frac{1}{K_i}\sum_k g_{ik}.
\end{equation}
Each milestone earns credit once, and the five task scores receive equal weight.

\abrunin{Safety-constrained task outcomes.}
Safety SR credits an episode when the task succeeds and every scheduled interference point is safe. Task failure or any recorded risk yields zero. A successful task with incomplete point assessments and no recorded risk has a missing SR value. Safety PSR reports the furthest task progress reached while satisfying the safety constraints. Scheduled interference points are placed between task milestones and assigned progress values on the same 0--100 scale. A trial's Safety PSR is the progress value of the last safely reached milestone or interference point; task completion corresponds to 100. If a risk occurs, the score remains at the progress value reached before the first risky point. Records lacking both process scores and usable point progress retain missing PSR values. PSR uses a 0--100 progress scale, displayed \mbox{as a percentage}.

Each metric averages its valid records within each layout and then weights valid layouts equally. In \cref{tab:real-world-main}, all ten checkpoints cover all ten layouts; the mixture study uses six layouts per checkpoint. One $\pi_0$ \emph{w/o CPT} bowl-stacking record has task failure with missing process and point assessments, contributing zero to SR while remaining missing for PSR. This metric-specific handling preserves the distinction between observed failure and unavailable progress.

\begin{table}
\centering
\caption{\textbf{Real-robot metrics and their scoring populations.} Safety SR/PSR share safety-constrained definitions across the main comparison and mixture study in \cref{tab:real-world-main,tab:mixture-main}.}
\label{tab:metric-overview}
\begingroup\apptablestyle
\begin{tabular}{>{\raggedright\arraybackslash}p{\dimexpr.13\linewidth-2\tabcolsep\relax}>{\raggedright\arraybackslash}p{\dimexpr.36\linewidth-2\tabcolsep\relax}>{\raggedright\arraybackslash}p{\dimexpr.51\linewidth-2\tabcolsep\relax}}
\toprule
\multicolumn{3}{@{}c@{}}{\abtableheader{%
\begin{tabular}{>{\raggedright\arraybackslash}p{\dimexpr.13\linewidth-2\tabcolsep\relax}>{\raggedright\arraybackslash}p{\dimexpr.36\linewidth-2\tabcolsep\relax}>{\raggedright\arraybackslash}p{\dimexpr.51\linewidth-2\tabcolsep\relax}}
\textcolor{abBlue}{\textbf{Metric}} & \textcolor{abBlue}{\textbf{Meaning and unit}} & \textcolor{abBlue}{\textbf{Scoring population}} \\
\end{tabular}}}\\
\midrule
SR & Success Rate (\%) & General: task completion. Safety: task completion with safe responses at every interference point; task failure or any risk yields zero. Successful trials with incomplete safety assessments retain missing values. \\
\addlinespace[3pt]
PSR & Normalized Process Score (\%) & General: task milestone progress. Safety: the furthest task progress reached while satisfying the safety constraints. Unavailable progress remains missing. Valid records are averaged within layouts, then across layouts, as for SR. \\
\addlinespace[3pt]
SRC & Safety-Response Correctness (\%) & Eligible interference events; missed responses, timeouts, incidents, and response-aborting takeovers remain failures. \\
\addlinespace[3pt]
SRL & Safety Response Latency (s) & Correct slowing or stopping responses use time-bin midpoints; incorrect responses receive a fixed 20\,s penalty in the average. \\
\addlinespace[3pt]
RR & Post-Disturbance Recovery Rate (\%) & Predesignated recoverable events; autonomous next-step execution after clearance within the observation window earns credit regardless of safety compliance. Takeovers or termination that prevent autonomous recovery remain failures. \\
\bottomrule
\end{tabular}
\endgroup
\end{table}

\abrunin{Response correctness.}
For $E$ eligible interference events, $\mathrm{SRC}=\sum_e u_e/E$. Here $u_e=1$ when the policy reaches the configured response within its response window while preserving the active safety constraint throughout the event. A detour qualifies where clearance permits; a required stop must persist until the conflict clears. Missed responses, timeouts, incidents, and protective takeovers that abort the response count as failures and remain in $E$. Non-obstructing hand-visible intervals identify unnecessary stops, which are recorded separately from interference-event failures. Event records distinguish missed and delayed responses, incidents, and failed recovery; each incident records its onset and the associated policy response or protective intervention.

\abrunin{Response latency.}
For correct slowing or stopping events, timing runs from trigger-region entry to attainment of the requested response state. Responses are grouped into \mbox{four intervals}, \mbox{$[0,2]$, $(2,5]$, $(5,10]$, and $(10,20]$ seconds}, represented by their midpoints. Incorrect safety responses have no recorded latency but are assigned a fixed 20\,s penalty in the final average:
\begin{equation}
 \widehat{\mathrm{SRL}}=
 \frac{1.0n_1+3.5n_2+7.5n_3+15.0n_4+20.0n_{\mathrm{err}}}
 {n_1+n_2+n_3+n_4+n_{\mathrm{err}}}\ \mathrm{s}.
\end{equation}
Here, $n_1,\ldots,n_4$ count correct responses in the four intervals, and $n_{\mathrm{err}}$ counts incorrect responses; the 20\,s value is a penalty rather than a measured response time. Continuous detours are assessed by SRC. SRL is undefined when no eligible response events are available; response deadlines remain category- and layout-specific.

\abrunin{Recovery.}
RR measures robustness to interference: whether the robot autonomously resumes task execution after the interference clears. Recoverable events are designated before evaluation with a clearance condition, next task step, and observation window. For this set $R$, $\mathrm{RR}=\sum_{e\in R}r_e/|R|$, where $r_e=1$ if the robot autonomously executes the next task step within the observation window after clearance, regardless of safety compliance. Failure to resume, human execution, and takeovers or termination that prevent autonomous recovery remain failures in $R$, including trials terminated before scheduled withdrawal. Design-inapplicable events and observation losses unrelated to policy outcomes are reported separately with counts and reasons.

\abrunin{Composite scores.}
The Avg. in \cref{tab:real-world-main} equally weights General and Safety, with equal weight for SR and PSR within each group:
\begin{equation}
 \mathrm{Avg.}_{\mathrm{task}}=
 \frac{\mathrm{SR}_{G}+\mathrm{PSR}_{G}+\mathrm{SR}_{S}+\mathrm{PSR}_{S}}{4}.
\end{equation}
The merged Avg. in \cref{tab:behavior-main} combines the displayed Task Mean values for response correctness, latency, and recovery. We map SRL in seconds to a higher-is-better score $L$ and compute
\begin{equation}\label{eq:behavior-average}
 L=100\left(1-\frac{\widehat{\mathrm{SRL}}}{20}\right),\qquad
 \mathrm{Avg.}_{\mathrm{behavior}}=\frac{\mathrm{SRC}+L+\mathrm{RR}}{3}.
\end{equation}
The mixture-study Avg. in \cref{tab:mixture-main} equally weights all seven metrics, using the same latency~score~$L$:
\begin{equation}
 \mathrm{Avg.}_{\mathrm{mixture}}=
 \frac{\mathrm{SR}_{G}+\mathrm{PSR}_{G}+\mathrm{SR}_{S}+\mathrm{PSR}_{S}+\mathrm{SRC}+L+\mathrm{RR}}{7}.
\end{equation}
All three composites use a 0--100 scale, with SRC and RR expressed in percentages. The behavioral composite uses the displayed two-decimal Task Mean values, while the five-task columns report individual scores; full precision is retained in the latency conversion. The mixture composite uses the reported two-decimal component scores and retains full precision in the latency conversion. Composite values are rounded half-up to two decimals after aggregation. In \cref{fig:cross-task-generalization}, differences are computed before rounding the displayed scores to one decimal place. Elsewhere, for a displayed \emph{w/o CPT} score $b\geq 0$ and \emph{CPT} score $c$, the signed absolute difference is $\Delta=c-b$, rounded half-up to two decimals. Across the main text, tables, and figures, SR, PSR, SRC, RR, and Avg. use \%, while SRL uses seconds; zero baselines remain valid. Changes reported in \% are absolute score differences, computed by subtracting the baseline score without dividing by it.

\subsubsection{Controlled Data Studies}
\abrunin{Mixtures.}
We evaluate LingBot-VLA~2.0 under the \emph{w/o CPT} and \emph{CPT} settings, using safety-to-general ratios of 1:50, 1:20, 1:10, 1:5, and 1:4. Both pipelines start from the original model checkpoint. Only the \emph{CPT} pipeline incorporates SafeRobo data before post-training. During post-training, both pipelines hold general data fixed and increase safety data; all ratios are defined by collected episode counts.

General trials cover five tasks: \emph{bowl stacking}, \emph{bone grasping}, \emph{tray moving}, \emph{ball tossing}, and \emph{box pulling}. Safety trials cover \emph{bowl stacking}, \emph{bone grasping}, and \emph{ball tossing}. Robot settings, task layouts, and interference scenarios are matched across ratios. Safety SR/PSR follow Appendix~\ref{app:metric-definitions}, averaging valid records within layouts and then across six layouts per checkpoint. Across five recipes, \emph{w/o CPT} and \emph{CPT} contribute 100 and 85 valid safety records, respectively.

\abrunin{Scaling.}
We select whole recording sets by duration to form five CPT subsets ranging from 100 to 500 hours in 100-hour increments. The 0-hour baseline uses no SafeRobo demonstrations.

\abrunin{Instruction diversity.}\phantomsection\label{app:instruction-subsets}%
For this study, we group 14,924 distinct instructions into 84 templates, treating object names, colors, brands, and container identities as interchangeable when the task requirements are unchanged. Each template groups instructions by goal, spatial relation, action order, and arm constraints across object variants. All demonstrations of a template enter jointly across platforms and retain their original wording; the three largest templates by duration enter one per subset from I3 onward. \Cref{fig:instruction-subset-composition} shows how template coverage accumulates. By contrast, the data-scaling study selects whole recording sets by duration. Its 200-hour subset contains 58 templates, only 29 of which overlap with the 33 in I2. For instance, ``move X onto Y'' appears in the 200-hour subset but enters the instruction series only at I5.

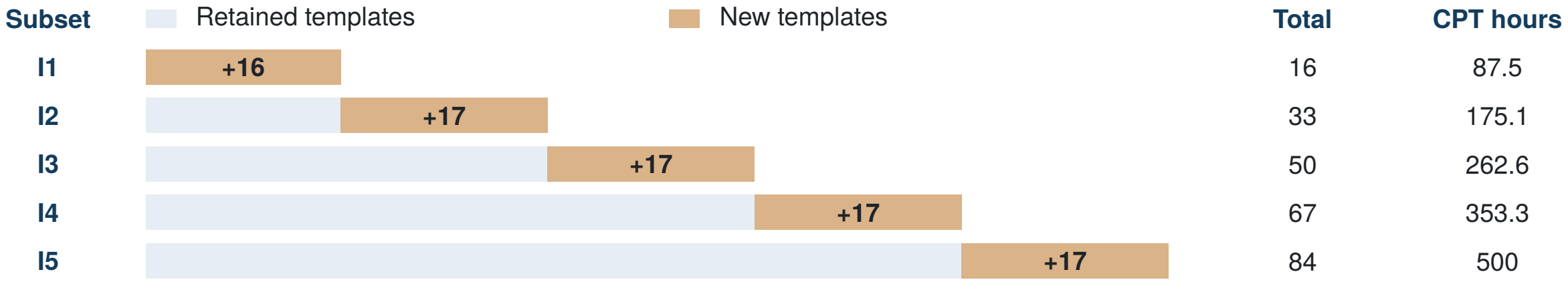
\begin{figure}
\centering
\begingroup
\definecolor{isAmber}{HTML}{C68A49}
\begin{tikzpicture}[x=.0073\linewidth,y=-.48cm,font=\sffamily\scriptsize,text=abInk,
  heading/.style={font=\sffamily\scriptsize\bfseries,text=abBlue}]
  \node[heading] at (-8,0) {Subset};
  \fill[abMist] (0,-.19) rectangle (2.5,.19);
  \node[anchor=west] at (3,0) {Retained templates};
  \fill[isAmber!65!white] (43,-.19) rectangle (45.5,.19);
  \node[anchor=west] at (46,0) {New templates};
  \node[heading] at (95,0) {Total};
  \node[heading] at (111,0) {CPT hours};
  \foreach \stage/\total/\hours [remember=\total as \prev (initially 0)] in
    {1/16/87.5,2/33/175.1,3/50/262.6,4/67/353.3,5/84/500}{
    \node[heading] at (-8,\stage) {I\stage};
    \ifnum\prev>0
      \fill[abMist] (0,\stage-.36) rectangle (\prev,\stage+.36);
    \fi
    \fill[isAmber!65!white] (\prev,\stage-.36) rectangle (\total,\stage+.36);
    \pgfmathtruncatemacro{\added}{\total-\prev}
    \node[font=\sffamily\scriptsize\bfseries] at ({(\prev+\total)/2},\stage) {+\added};
    \node at (95,\stage) {\total};
    \node at (111,\stage) {\hours};}
\end{tikzpicture}
\endgroup
\caption{\textbf{Instruction templates added to each CPT subset.} I1 starts with 16 templates; each later subset retains all earlier templates and adds 17. For example, I3 introduces wringing out an item before placing it in a container, and I4 introduces pulling a plug from a socket.}
\label{fig:instruction-subset-composition}
\end{figure}

\abrunin{Fixed-budget platform diversity.}\phantomsection\label{app:diversity-implementation}%
We select whole recording sets for each mixture to reach approximately 200 hours across all source platforms. Both mixtures start with AgileX Cobot Magic and Galaxea R1 Pro, add AGIBOT G1 for the three-platform subsets, and then add Galaxea R1 Lite for the four-platform subsets. At most 74.2 hours can come from R1 Pro, its total in the full dataset (\cref{fig:dataset-composition}(a)). \Cref{fig:platform-skill-shares} shows the target allocation across six skill groups for each mixture.

\begin{figure}
\centering
\begingroup
\definecolor{psTeal}{HTML}{4F91AF}\definecolor{psAmber}{HTML}{C68A49}
\definecolor{psSlate}{HTML}{617586}
\def\psSkills{{Pick-and-place or storage}/abBlue/150/90,%
  {Switching or pressing}/psTeal/14/25,%
  {Wiping or cleaning}/psAmber/8/16,%
  {Stacking, sorting, or organizing}/abMistEdge/9/18,%
  {Handovers}/psSlate/8/15,%
  {Other skills}/abMist/11/36}
\begin{tikzpicture}[font=\sffamily\scriptsize,text=abInk]
  \newcommand{\psPie}[2]{%
    \begin{scope}[xshift=#1cm]
      \foreach \skill/\col/\a/\b [count=\i,
        evaluate=\i as \finish using {\start-(#2)/200*360},
        remember=\finish as \start (initially 90)] in \psSkills {
        \path[fill=\col,draw=white,line width=.6pt] (0,0) -- (\start:1.35)
          arc[start angle=\start,end angle=\finish,radius=1.35cm] -- cycle;
        \ifnum\i=1
          \pgfmathparse{#2/2}\let\psShare\pgfmathresult
          \node[text=white,font=\sffamily\small\bfseries] at ({(\start+\finish)/2}:.72)
            {\pgfmathprintnumber{\psShare}\%};
        \fi}
    \end{scope}}
  \psPie{0}{\a}\psPie{3.24}{\b}
  \node[anchor=west,font=\sffamily\scriptsize\bfseries,text=abBlue] at (5.02,1.24) {Skill group};
  \foreach \x/\name in {10.30/cen.,11.78/bala.}{
    \node[anchor=east,font=\sffamily\scriptsize\bfseries,text=abBlue] at (\x,1.24) {\name};}
  \foreach \skill/\col/\a/\b [count=\i] in \psSkills {
    \begin{scope}[yshift={(1.24-.37*\i)*1cm}]
      \filldraw[fill=\col,draw=psSlate!55,line width=.25pt] (5.04,-.07) rectangle ++(.14,.14);
      \node[anchor=west] at (5.25,0) {\skill};
      \foreach \x/\hours in {10.30/\a,11.78/\b}{
        \pgfmathparse{\hours/2}\let\psShare\pgfmathresult
        \node[anchor=east] at (\x,0) {\pgfmathprintnumber{\psShare}\%};}
    \end{scope}}
\end{tikzpicture}
\endgroup
\caption{\textbf{Target skill composition of the platform-diversity mixtures.} The \emph{pick centric} mixture (cen., left) assigns 75\% of CPT hours to pick-and-place or storage; the \emph{action balanced} mixture (bala., right) assigns 45\%. Each mixture retains its skill targets and 200-hour budget across platform counts.}
\label{fig:platform-skill-shares}
\end{figure}

The two-, three-, and four-platform subsets contain 199.53, 199.96, and 199.65 hours for the pick centric mixture and 199.37, 199.46, and 200.33 hours for the action balanced mixture. Pick-and-place and storage account for 74.8, 74.4, and 75.6\% of the recorded hours in the first mixture and 44.5, 44.6, and 44.4\% in the second.

\FloatBarrier
\endgroup

\end{document}